\pdfoutput=1
\documentclass[letterpaper, 10 pt, conference]{ieeeconf}
\IEEEoverridecommandlockouts%
\usepackage[utf8]{inputenc}
\usepackage[T1]{fontenc}
\usepackage{graphicx}
\graphicspath{{figures/}}
\usepackage{amsmath,amssymb,amsfonts}
\usepackage{booktabs}
\usepackage{multirow}
\usepackage{makecell}
\usepackage{array}
\usepackage{xcolor}
\usepackage{colortbl}
\usepackage{cite}
\usepackage{url}
\usepackage[hidelinks]{hyperref}
\usepackage[capitalise]{cleveref}%
\crefname{figure}{Fig.}{Figs.}\Crefname{figure}{Fig.}{Figs.}
\crefname{table}{Table}{Tables}\Crefname{table}{Table}{Tables}
\crefname{section}{Sec.}{Secs.}\Crefname{section}{Sec.}{Secs.}
\crefname{equation}{Eq.}{Eqs.}\Crefname{equation}{Eq.}{Eqs.}

\usepackage[protrusion=false]{microtype}%
\AtBeginDocument{%
  \setlength{\abovedisplayskip}{4pt plus 2pt minus 2pt}\setlength{\belowdisplayskip}{4pt plus 2pt minus 2pt}%
  \setlength{\abovedisplayshortskip}{2pt plus 2pt}\setlength{\belowdisplayshortskip}{4pt plus 2pt minus 2pt}}
\makeatletter%
\def\section{\@startsection{section}{1}{\z@}{1.0ex plus 1ex minus 0.3ex}{0.4ex plus .5ex}{\normalfont\normalsize\centering\scshape}}
\def\subsection{\@startsection{subsection}{2}{\z@}{1.0ex plus 1ex minus 0.3ex}{0.4ex plus .3ex}{\normalfont\normalsize\itshape}}
\makeatother

\makeatletter
\def\bstctlcite#1{\@bsphack\if@filesw\immediate\write\@auxout{\string\citation{#1}}\fi\@esphack}
\makeatother

\newcommand{\method}{GOLD}
\definecolor{heat}{HTML}{A9B0EE}
\newcommand{\heat}[1]{\cellcolor{heat!#1}}
\newlength{\heatgap}
\newcolumntype{G}{!{\hspace{\heatgap}}}
\newcommand{\hd}[1]{\makebox[1.75em]{#1}}

\title{\LARGE \bf
GOLD: Gravity-Free, Orientation-Invariant LiDAR Place Recognition with Utonia-Distilled Features
}

\author{Simone Ferrari, Emanuele Giacomini, Luca Di Giammarino, and Giorgio Grisetti%
\thanks{The authors are with Sapienza University of Rome, Italy (e-mail: \{s.ferrari, giacomini, digiammarino, grisetti\}@diag.uniroma1.it).}%
}
\IEEEaftertitletext{\vspace{-1\baselineskip}}%
\hypersetup{pdftitle={GOLD: Gravity-Free, Orientation-Invariant LiDAR Place Recognition with Utonia-Distilled Features},
            pdfauthor={Simone Ferrari, Emanuele Giacomini, Luca Di Giammarino, Giorgio Grisetti}}

\begin{document}

\maketitle
\thispagestyle{empty}
\pagestyle{empty}

\begin{abstract}
LiDAR place recognition is mostly studied on road vehicles, where the sensor stays level.
Handheld and aerial platforms and tilted mounts offer no such guarantee.
The strongest methods, however, rely on bird's-eye views, range images, or networks trained on upright scans, and degrade already at a moderate tilt.
We propose to learn the orientation invariance in the point features themselves, by distilling a 3D foundation model into a compact student whose input we rotate at random.
The features of the foundation model transfer across sensors and scenes, but change with the orientation of the scan.
The student learns to reproduce those of the upright scan from any orientation.
The descriptors and the geometric verifier that we build on the student thus need no inertial unit and no ground plane.
The verifier returns the six-degree-of-freedom relative pose.
We train on a few KITTI sequences and evaluate zero-shot on single raw scans from handheld, aerial, and vehicle datasets.
Within a session, our method, \method{}, is ahead of the strongest methods that assume a level sensor, on handheld and aerial platforms and on sensors with few beams.
Its recall stays flat when we rotate the scans onto their side, where the released models that we tested collapse.
\method{} runs online on a desktop GPU.
We release code and weights at \url{https://github.com/rvp-group/gold}.
\looseness=-1
\end{abstract}

\bstctlcite{gold:BSTcontrol}
\section{Introduction}
\label{sec:intro}

A robot that recognizes a place it has visited before can correct the drift accumulated in its map and localize itself again in a map built earlier~\cite{vidanapathirana2022logg3d,ma2022overlaptransformer}.
LiDAR place recognition, however, has mostly been developed on road vehicles such as that of KITTI~\cite{geiger2012kitti}, where the sensor sits level on the roof.
The platforms that now carry LiDAR into the field offer no such guarantee.
Handheld and backpack devices~\cite{ramezani2020newercollege,oh2024forests} tilt with the operator's gait and with the terrain, aerial vehicles pitch and roll, and some sensors are mounted vertically or at an angle~\cite{nguyen2022ntuviral,zhang2025yuto} to widen the field of view.
We address place recognition for these platforms, from a single raw scan in any orientation, without accumulating or leveling scans.

Nearly every strong method encodes the scan in a representation that assumes a known gravity direction.
Bird's-eye-view images~\cite{luo2025bevplacepp}, range images~\cite{ma2022overlaptransformer,jung2025imlpr}, and the polar bins of Scan Context~\cite{kim2018scancontext} project the scan along or around the vertical axis of the sensor.
Point and voxel networks~\cite{komorowski2022minkloc3dv2,vidanapathirana2022logg3d,griffiths2026hotflocpp} are trained on upright data and inherit the assumption from their training set.
We call \emph{heading} the rotation of the sensor about gravity, \emph{tilt} the angle between its vertical axis and gravity, and \emph{orientation} the two together.
Many of these methods are invariant to heading, the main rotation of a road vehicle, but not to tilt.
As we will show, the released models that we test lose recall already at a moderate tilt, and collapse when we rotate the scan onto its side.

Existing remedies need extra inputs or dense scans, or lose discrimination.
Leveling the scan restores the vertical, but needs an inertial unit or odometry.
Hand-crafted invariant descriptors with geometric verification~\cite{yuan2023std,yuan2024btc} are designed for dense or accumulated scans.
A network can be invariant by construction~\cite{lin2022se3equivariant,zhu2023e2pn,tian2024vninet,hao2024rianet}, or be trained under rotations.
A core reason why neither option has replaced the upright methods is that the invariance has come at the cost of discrimination~\cite{tian2024vninet,yang2025raloc}.
We observe the same on the point and voxel networks that we retrain under rotations.

\begin{figure}[t]
  \centering
  \includegraphics[width=\columnwidth]{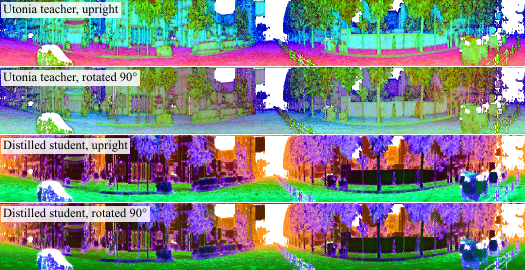}
  \caption{\textbf{Distilled orientation-invariant features.}
  We show one HeLiPR~\cite{jung2024helipr} scan, upright and rotated by 90$^\circ$ about a horizontal axis, as range images in the upright frame.
  We color each point by its feature from the frozen Utonia teacher and from our distilled student.
  Each model has its own projection to colors, the same for both scans.
  The teacher's features change with the orientation of the scan, and the student's barely do.}
  \label{fig:teaser}
\end{figure}

Our core idea is to learn the orientation invariance in the point features themselves, by distilling a self-supervised 3D foundation model~\cite{wu2025sonata,zhang2025concerto,zhang2026utonia} under random rotations.
The most recent such model, Utonia~\cite{zhang2026utonia}, produces point features that transfer across sensors and scenes.
Its pretraining scenes, however, are upright, and its features change with the orientation of the scan (\cref{fig:teaser}).
We thus propose to distill this model, the teacher, into a compact student, while we rotate the student's input at random and mask it to imitate other sensors.
We keep the teacher's features of the upright scan as the target, so the student learns the same discriminative features at any orientation (\cref{fig:teaser,fig:invariance}).

On the student's features, we build a global descriptor, local descriptors, and a geometric verifier, so that the whole system works at any orientation, without an inertial unit or a ground plane.
Because the feature of a single point is too ambiguous to match in repetitive scenes such as forests~\cite{knights2023wildplaces}, we pool the features in concentric shells around keypoints, using distances only, into \emph{shell-context} descriptors.
The verifier matches these descriptors, ranks the candidates by their registration to the query, and returns the six-degree-of-freedom (6-DoF) relative pose.
We call the resulting system \method{} (Gravity-free, Orientation-invariant LiDAR place recognition with Utonia-Distilled features).

We train \method{} on a few KITTI sequences and evaluate it zero-shot on single raw scans from handheld, aerial, and vehicle datasets.
When the query and the database come from the same session, \method{} is ahead of the strongest upright methods on handheld and aerial platforms and on sensors with few beams, and close to them on the dense roof-mounted sensor of KITTI.
Its recall stays flat when we rotate the scans onto their side, and it runs online on a desktop GPU.

To summarize, our contributions are:
(i) we propose a distillation recipe that turns a 3D foundation model pretrained on upright scenes into orientation-invariant point features for LiDAR place recognition,
(ii) we introduce shell-context descriptors of those features, which make geometric verification succeed in repetitive scenes, and
(iii) we define an evaluation protocol for orientation-invariant place recognition on single raw scans, with rotated queries, tilted mounts, and a control leveled with the ground-truth vertical.
\section{Related Work}
\label{sec:related}

We first review how existing descriptors depend on the vertical.
We then review orientation invariance and the use of foundation models, and finally verification.

\textbf{LiDAR place recognition and the upright assumption.}
Most global descriptors assume an upright or leveled frame, in which heading is the only free rotation.
This holds for the polar bins of Scan Context~\cite{kim2018scancontext} and its descendants, for point and voxel networks from PointNetVLAD~\cite{uy2018pointnetvlad} through MinkLoc3Dv2~\cite{komorowski2022minkloc3dv2} and LoGG3D-Net~\cite{vidanapathirana2022logg3d} to HOTFLoc++~\cite{griffiths2026hotflocpp}, and for projections of the scan to a range image~\cite{chen2020overlapnet,ma2022overlaptransformer,jung2025imlpr} or to a bird's-eye view~\cite{luo2025bevplacepp}.
Polar and projection methods can be invariant to heading by a circular shift~\cite{kim2018scancontext,ma2022overlaptransformer} or by rotation-equivariant feature maps of the bird's-eye view~\cite{luo2025bevplacepp}, and point and voxel networks learn this invariance from rotations about the vertical~\cite{vidanapathirana2022logg3d,griffiths2026hotflocpp}.

The evaluations of BEVPlace++~\cite{luo2025bevplacepp} and ImLPR~\cite{jung2025imlpr} also rotate the scans about the vertical only.
Among the benchmarks with tilted or spinning sensors, Wild-Places~\cite{knights2023wildplaces} releases submaps rather than raw scans, and the sensors of NTU VIRAL~\cite{nguyen2022ntuviral} and YUTO~\cite{zhang2025yuto} keep the same mount at both visits.
Unlike these works, we evaluate single raw scans rotated onto their side, with BEVPlace++ leveled with the ground-truth vertical as a control.

\textbf{Orientation invariance by construction, by gravity, or by training.}
Existing methods obtain orientation invariance in three ways.
First, a method can be invariant by construction.
Lin et al.~\cite{lin2022se3equivariant} obtain invariant global descriptors from an equivariant point network~\cite{zhu2023e2pn}, VNI-Net~\cite{tian2024vninet} from equivariant vector neurons, and RIA-Net~\cite{hao2024rianet} from hand-designed rotation-invariant point features.
Among hand-crafted methods, ISHOT~\cite{guo2019ishot} votes with intensity-augmented local descriptors, and STD~\cite{yuan2023std} and BTC~\cite{yuan2024btc} describe triangles of plane keypoints by their side lengths and verify every candidate geometrically.
STD and BTC, however, extract their keypoints from planes in dense or accumulated scans.
Second, leveling with an inertial or odometric estimate of gravity turns an upright method into a leveled one, at the cost of extra inputs.
Third, a network can learn the invariance from rotated training data, although RALoc~\cite{yang2025raloc}, a LiDAR localization method, argues that such augmentation compromises the performance of the network.
We also learn the invariance, but through distillation, with the features of a 3D foundation model on the upright scan as the target.
We further pool the learned features in concentric shells, in the manner of shape contexts~\cite{frome2004regional,tombari2010usc}, into local descriptors that are invariant as well.

\textbf{Foundation models in place recognition.}
In vision, AnyLoc~\cite{keetha2024anyloc} showed that the features of a self-supervised foundation model, aggregated with VLAD, transfer across domains without training.
ImLPR~\cite{jung2025imlpr} argues that LiDAR place recognition lacks suitable 3D foundation models.
It thus applies such vision models to a range image of the scan, which reintroduces the vertical.
The self-supervised 3D models Sonata~\cite{wu2025sonata}, Concerto~\cite{zhang2025concerto}, and Utonia~\cite{zhang2026utonia} are pretrained on upright scenes, and Utonia reports that its features keep the gravity alignment of scenes.
Instead of freezing such a model or projecting the scan, we distill it under rotations into a LitePT student~\cite{yue2026litept}.

\textbf{Shortlists, verification, and pose.}
\looseness=-1 We build our shortlist and our verifier from components that exist separately.
Retrieval by local features with an aggregated selective match kernel~\cite{tolias2016asmk} comes from image retrieval, and to our knowledge no LiDAR method has used it.
To re-rank a shortlist, HOTFLoc++~\cite{griffiths2026hotflocpp} uses its own local features, and SpectralGV~\cite{vidanapathirana2023spectralgv} the spectral consistency~\cite{leordeanu2005spectral} of the matches.
Our verifier combines mutual matching, spectral consistency, registration with Kabsch~\cite{kabsch1976solution} and iterative closest point (ICP)~\cite{besl1992icp}, overlap, and a free-space check on range images~\cite{steder2011place} into one score, and returns a 6-DoF pose at any orientation.
\section{Method}
\label{sec:method}

\begin{figure*}[t]
  \centering
  \includegraphics{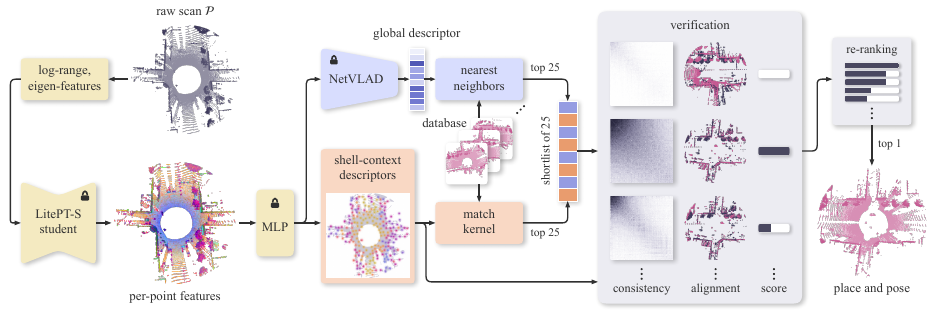}
  \caption{\textbf{\method{} at inference.}
  From a raw scan in any orientation, we compute point features with the student, and pool them into one global descriptor and into shell-context descriptors at keypoints.
  With both, we retrieve a shortlist of database scans, verify each candidate by registering it to the query, and return the best one as the recognized place, with its pose.}
  \label{fig:architecture}
\end{figure*}

Our core idea is to learn the orientation invariance in the point features, so that everything we build on them works at any orientation.
\method{} takes one raw scan and returns, against a database of raw scans, a ranked list of candidates, the relative pose to the best one, and a confidence (\cref{fig:architecture}).
We first compute one feature per point that does not depend on the orientation of the scan, with a student network distilled from a 3D foundation model (\cref{sec:distill}).
We then pool these features into one global descriptor per scan and into local shell-context descriptors at keypoints (\cref{sec:desc}), and retrieve a shortlist of database scans with both (\cref{sec:shortlist}).
Finally, we verify each candidate by registering it to the query, which gives the final ranking, the relative pose, and the confidence (\cref{sec:verify}).
We use no intensity, no inertial unit, and no ground plane at any stage.

We train the student and the head of the global descriptor on sequences 03--10 of KITTI~\cite{geiger2012kitti}.
On the same sequences, we fit the principal axes of the shell-context descriptors and the vocabulary of the match kernel.
Retrieval and verification involve no training.

\subsection{Orientation-invariant features by distillation}
\label{sec:distill}

\begin{figure}[t]
  \centering
  \includegraphics[width=\columnwidth]{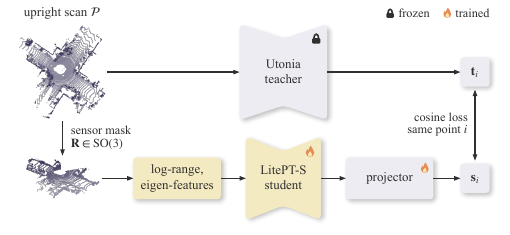}
  \caption{\textbf{Distillation of orientation-invariant features.}
  The frozen teacher sees the upright scan, and the student sees the same scan after a random sensor mask and a random 3D rotation.
  Points keep their index, so the student learns to reproduce the teacher's upright feature of each point from any orientation and sampling.
  We discard the projector after distillation.}
  \label{fig:distill}
\end{figure}

\looseness=-1 As we want point features that are as discriminative as those of a 3D foundation model but do not change when the scan rotates, we train the student to output, for each point of a rotated and masked scan, the feature that the frozen model computes for the same point of the upright scan (\cref{fig:distill}).

\textbf{Teacher.}
As the teacher, we use Utonia~\cite{zhang2026utonia}, a 3D foundation model with 137\,M parameters.
We keep it frozen, and run it with its outdoor settings on the upright scan, voxelized at 5\,cm.
As the target of a point, we concatenate its features at the five encoder levels, 1\,386 values in total.
The teacher describes local structure well and transfers across sensors~\cite{zhang2026utonia}, but it is not invariant to orientation.
Coordinates and normals oriented toward the sensor enter its input, and its pretraining keeps scenes upright within a few degrees~\cite{zhang2026utonia}.

\textbf{Student.}
\looseness=-1 As the student, we use a LitePT-S~\cite{yue2026litept} with 12.7\,M parameters, which outputs one 72-dimensional feature per occupied 5\,cm voxel.
We attach this feature to one point of the voxel, and from here on call these points the points of the scan.
During training only, a projector maps the feature to the 1\,386 target values.
The student's input features are invariant by construction.
Each point carries the logarithm of its range and six shape features, such as linearity and planarity, that depend only on the eigenvalues of the covariance of its 16 nearest neighbors.
We give it no normal, no height, and no intensity.
The LitePT architecture itself is not invariant to orientation, because its sparse convolutions, point serialization, and rotary position encoding are all axis-aligned.
The student must thus learn the invariance.

\textbf{Distillation.}
The student sees each training scan after two random changes, while its target stays the same.
First, a mask in the upright frame imitates other sensors by subsampling the beams, reducing the maximum range, narrowing the vertical field of view, dropping points at random, and occluding an azimuth sector.
We then rotate the masked scan about the sensor origin by a random $\mathbf{R}$, and voxelize it at 5\,cm after the rotation.
We draw $\mathbf{R}$ uniformly over the rotation group SO(3) with probability 0.6, about the vertical only with probability 0.2, and keep the scan upright otherwise.
Every surviving point keeps its index, so the regression target is the teacher's feature of the same point in the full upright scan.

\looseness=-1 Let $\mathbf{t}_i^{l}$ be the teacher's level-$l$ feature of point $i$ in the upright scan, and $\mathbf{s}_i^{l}$ the student's projected feature of the same point in the masked, rotated scan.
We minimize the cosine distance between the two, averaged over the five levels and over a random subset $\mathcal{V}$ of the points, which bounds the memory of the targets:
\begin{equation}
\mathcal{L}=\frac{1}{5\,|\mathcal{V}|}\sum_{l=1}^{5}\sum_{i\in\mathcal{V}}\Big(1-\cos\big(\mathbf{s}_i^{l},\mathbf{t}_i^{l}\big)\Big).
\label{eq:loss}
\end{equation}
We keep the final checkpoint and never fine-tune the student.

\subsection{Descriptors}
\label{sec:desc}

From the student's features, we compute one global descriptor per scan, for retrieval, and local descriptors at keypoints, for retrieval and for verification.

\begin{figure}[t]
  \centering
  \includegraphics[width=\columnwidth]{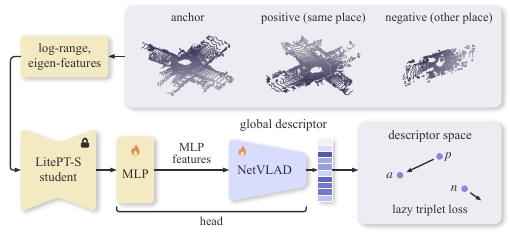}
  \caption{\textbf{Training of the global descriptor.}
  We freeze the student and train only the head, a multilayer perceptron (MLP) followed by a NetVLAD layer.
  Every scan receives its own random rotation, and the lazy triplet loss pulls the positive toward the anchor and pushes the negative away.}
  \label{fig:head}
\end{figure}

\textbf{Global descriptor.}
\looseness=-1 To compute the global descriptor, we train a head of two blocks, with 4.3\,M parameters in total, on the frozen student (\cref{fig:head}).
A multilayer perceptron (MLP) with two layers first maps the feature of each point to a unit 256-dimensional vector, which we call the MLP feature of the point.
A NetVLAD layer~\cite{arandjelovic2016netvlad,uy2018pointnetvlad} then aggregates the MLP features of the scan over 64 clusters and projects the result to a unit 256-dimensional vector, the global descriptor.
We train the head with the lazy triplet loss~\cite{uy2018pointnetvlad} on the training pairs of OverlapTransformer~\cite{ma2022overlaptransformer}, where a positive has a range-image overlap above 0.3~\cite{chen2020overlapnet} with the anchor.
We rotate every scan of every triplet by its own random rotation, drawn as in the distillation.

\textbf{Shell-context descriptors.}
A point's own feature is too ambiguous to match where structure repeats, but the arrangement of features around it is not.
We thus describe each keypoint by the features found at increasing distances from it.
Unlike 3D shape contexts~\cite{frome2004regional,tombari2010usc}, we put learned features in shells and use no angular bins, which would require a reference frame.
We pool the MLP features rather than the student's own, as they matched better on KITTI 02.
We average them within 0.5\,m cells and normalize the result, which gives each occupied cell $c$ a centroid and a unit feature $\mathbf{u}_c$.
As keypoints, we take one point per 1\,m cell, and at most 2\,000 per scan.
For a keypoint $\mathbf{p}$ and the six shells with outer radii of 1, 2, 4, 8, 16, and 32\,m, we define the descriptor as
\begin{equation}
\mathbf{d}(\mathbf{p})=\big[\mathbf{W}_r^{\!\top}(\mathbf{m}_r(\mathbf{p})-\boldsymbol{\mu}_r)\big]_{r=1}^{6},
\;
\mathbf{m}_r(\mathbf{p})=\operatorname{norm}\!\sum_{c\in\mathcal{C}_r(\mathbf{p})}\mathbf{u}_c,
\label{eq:shell}
\end{equation}
where $\mathcal{C}_r(\mathbf{p})$ is the set of cells whose centroid lies in shell $r$, $\operatorname{norm}$ scales a vector to unit length, and $\mathbf{m}_r$ is zero for an empty shell.
$\boldsymbol{\mu}_r$ and $\mathbf{W}_r$ are the mean and the 32 principal axes of shell $r$ on the training sequences.
The descriptor uses distances only, but its cells and keypoints come from axis-aligned grids.
It is thus invariant only up to their resampling, like the student's features (\cref{fig:invariance}).

\subsection{Shortlist}
\label{sec:shortlist}

To add the revisits that the global descriptor misses, we retrieve a second list with the shell-context descriptors.
The first list holds the 25 database scans nearest to the query in the space of the global descriptor.
The second holds the 25 scans with the largest similarity under an aggregated selective match kernel~\cite{tolias2016asmk} over the shell-context descriptors.
We fit the vocabulary of the kernel, 1\,024 words, by spherical $k$-means on the training sequences, and set the selectivity exponent to 3~\cite{tolias2016asmk}.
We interleave the two lists, drop the duplicates, and verify the first 25 entries, which form the shortlist.
The remaining entries stay behind the shortlist in the final ranking, unverified.

\subsection{Verification and pose}
\label{sec:verify}

To decide which candidate of the shortlist is the revisit, we register each candidate to the query and score the registration.
We count the matches that agree on one rigid motion, and lower the count when the aligned scans overlap little or contradict each other's free space.

\textbf{Matches and spectral consistency.}
For every candidate, we match the shell-context descriptors of the query keypoints and of the candidate keypoints, and keep a match when each descriptor is among the two nearest of the other.
We then score the matches by their pairwise geometric consistency~\cite{leordeanu2005spectral}, as in SpectralGV~\cite{vidanapathirana2023spectralgv}.
For two matches $a$ and $b$, between the query keypoints $\mathbf{p}_a$, $\mathbf{p}_b$ and the candidate keypoints $\mathbf{q}_a$, $\mathbf{q}_b$, the entry of the consistency matrix $\mathbf{M}$ is
\begin{equation}
M_{ab}=\Big[1-\Big(\frac{\|\mathbf{p}_a-\mathbf{p}_b\|-\|\mathbf{q}_a-\mathbf{q}_b\|}{\sigma}\Big)^{2}\Big]_{+},
\quad \sigma=0.5\,\mathrm{m},
\label{eq:spectral}
\end{equation}
where $[\cdot]_+$ sets negative values to zero.
We take the leading eigenvalue $\lambda$ of $\mathbf{M}$ as a soft count of the largest set of mutually consistent matches, and the entries of the leading eigenvector as the weights of the matches in that set.

\textbf{Pose, overlap, and free space.}
We estimate the relative pose with a weighted Kabsch solution~\cite{kabsch1976solution} on the 50 matches with the largest weights, and refine it with three ICP iterations~\cite{besl1992icp} on 1\,500 random query points.
We then take two measures on the aligned scans, both averaged over the two directions.
The overlap is the fraction of points with a close neighbor in the other scan.
The free-space consistency $\mathrm{vis}$ is the fraction of points of one scan that the other sensor did not see through, which we read from the range image of the other scan in its own frame~\cite{steder2011place}.

\textbf{Score and confidence.}
We rank the candidates by
\begin{equation}
\mathrm{score}=\lambda\cdot\mathrm{overlap}\cdot\mathrm{vis}^{2}.
\label{eq:score}
\end{equation}
The top candidate is the recognized place, together with its refined pose, and its $\lambda$ is the confidence of this answer.
We chose this score and this confidence on KITTI 02 and 08, and measure each term of the score in \cref{tab:abl}(b).
\section{Experiments}
\label{sec:experiments}

We test the invariance of \method{} under rotation, compare it with the baselines on the scans as recorded, ablate its parts, and report its cost and the accuracy of its pose.

\subsection{Setup}

\textbf{Data and training.}
We use only KITTI~\cite{geiger2012kitti} for training, fitting, and selection (\cref{sec:method}).
We chose every hyperparameter on sequence 02, unused in our training, and the training-free settings of the shortlist and of the verifier on sequences 02 and 08.
We distill the student for 30 epochs, in about 7 hours on one GPU.
We train the head for 10 epochs, in about 12 hours, and keep the epoch with the best area under the precision--recall curve (AUC) on KITTI 02.
Utonia's pretraining data~\cite{zhang2026utonia} contain every KITTI sequence, including 00, our in-domain reference, but none of the other datasets of \cref{tab:data}.
We use those zero-shot, with no parameter of \method{} tuned on them.
They are Newer College~\cite{ramezani2020newercollege} in its multi-camera extension (Cloister, Maths-Easy, Stairs, Underground-Easy), the Oxford forests~\cite{oh2024forests} (Evo, Wytham), HeLiPR~\cite{jung2024helipr} (Town01 VLP-16 and OS2-128, Town03 VLP-16), NTU VIRAL~\cite{nguyen2022ntuviral} (every flight), and YUTO MMS~\cite{zhang2025yuto} (B, C).
The horizontal and vertical sensors of NTU VIRAL give three settings: both horizontal (hh), both vertical (vv), and horizontal database with vertical queries (hv).

\begin{table}[t]
\centering\scriptsize\setlength{\tabcolsep}{2pt}
\caption{Evaluation data.
Queries: scans scored in the precision--recall sweep (with a revisit in parentheses).}
\label{tab:data}
\begin{tabular}{llccc}
\toprule
Dataset & Platform, sensor & Seq. & Scans & Queries \\
\midrule
Newer College & handheld, OS0-128 & 4 & 2\,517 & 2\,203 (837) \\
Oxford forests & backpack, XT32 / QT64 & 2 & 1\,627 & 1\,603 (600) \\
HeLiPR & vehicle, VLP-16 + OS2-128 & 3 & 24\,454 & 20\,619 (5\,821) \\
NTU VIRAL & aerial, 2$\times$ OS1-16 & 18 & 19\,175$\times$2 & 15\,304 (11\,090) \\
YUTO MMS & vehicle, HDL-32E at 45$^\circ$ & 2 & 7\,888 & 6\,852 (647) \\
KITTI & vehicle, HDL-64E & 1 & 4\,541 & 4\,390 (952) \\
\bottomrule
\end{tabular}
\end{table}

\textbf{Protocol.}
\looseness=-1 Every method receives the same single raw scans, queries, and ground truth, and only the leveled runs receive the vertical.
Unless stated otherwise, recognition is within a session.
The database of a query then holds the earlier scans of its own sequence, and a revisit is a database scan within 4\,m.
We remove from every candidate list the scans less than 15\,m of travel before the query, or 10 to 30\,m on Newer College depending on the sequence, as they are too recent to count as revisits.
We leave out of the precision--recall sweep the queries with only such recent scans within 4\,m, as their place is neither revisited nor new.
On KITTI 00, the revisits are instead the loops of OverlapTransformer~\cite{ma2022overlaptransformer}, with a range-image overlap above 0.3~\cite{chen2020overlapnet}.
On YUTO, whose sensor is tilted by 45$^\circ$, a pass in the opposite direction shows other surfaces, so we count as revisits only the scans whose direction of travel is within 60$^\circ$ of that of the query.
For inter-session recognition, we query HeLiPR's Town03 against all of Town01, recorded with the same VLP-16, with revisits within 5\,m.
Sweeping the confidence of each method, we report the AUC and the recall at full precision ($R_{100}$), both in percent.
As the confidence, we take the distance between the global descriptors of the query and of its top candidate for a learned baseline, the re-ranking score for HOTFLoc++, and the verification score for STD and BTC.
We also report the recall at 1 (R@1), as a fraction of the queries with a revisit, and average all three over the sequences of each dataset.
To test the invariance to orientation alone, we rotate the queries about a random horizontal axis by 30$^\circ$ or 90$^\circ$, the same for every method, and keep the database as recorded.
The student and the head see such rotations in training.
A rotation changes the frame of a scan but not its field of view, whereas tilting the sensor changes both.
The run spread of \cref{tab:abl} is the range of each metric over three full training runs, the reported run and two that also shift the voxel grid at random during distillation.

\textbf{Baselines.}
\looseness=-1 As baselines, we take the learned families of \cref{sec:related} and the triangle descriptors: BEVPlace++~\cite{luo2025bevplacepp}, ImLPR~\cite{jung2025imlpr}, LoGG3D-Net~\cite{vidanapathirana2022logg3d}, MinkLoc3Dv2~\cite{komorowski2022minkloc3dv2}, HOTFLoc++~\cite{griffiths2026hotflocpp}, E2PN with generalized-mean (GeM) and NetVLAD heads~\cite{lin2022se3equivariant}, STD~\cite{yuan2023std}, and BTC~\cite{yuan2024btc}.
We use the authors' released weights and configurations, chosen on KITTI 02 where a release offers several, as for HOTFLoc++ and MinkLoc3Dv2.
We found no released weights for VNI-Net~\cite{tian2024vninet} or RIA-Net~\cite{hao2024rianet}.
BTC runs in its outdoor configuration, as the indoor one exceeded our time budget.
The released BEVPlace++ was trained on KITTI 00, LoGG3D-Net on the other KITTI sequences, ImLPR on other sequences of HeLiPR, and the other learned models on none of our datasets.
BEVPlace++ has no re-ranker, so we re-rank its candidates by the inliers of its own pose estimation.
We keep the global distance as its confidence, as the inlier count gave a lower AUC on KITTI 02.
Each re-ranking variant re-ranks 25 candidates, the size of our shortlist.
Since our augmentation alone might explain our margins, we also retrain three baselines on KITTI 03--10 under our rotations (``our aug.'').
BEVPlace++ and LoGG3D-Net keep their authors' recipe and also receive our sensor masks, and we fine-tune MinkLoc3Dv2 from its released weights with the loss of our head.
As a control, we further run BEVPlace++ on scans leveled with the known mount on YUTO and NTU VIRAL, and elsewhere with their ground-truth vertical, which is the best that a perfect inertial unit could give.
STD and BTC were designed for dense or accumulated scans, and ImLPR accumulates the scans of sensors with few beams, but every method receives single scans here.
We dropped LoGG3D-Net with SpectralGV~\cite{vidanapathirana2023spectralgv}, as its released code takes up to 10\,s per query (\cref{tab:cost}).

\begin{table*}[t]
\centering\scriptsize\setlength{\tabcolsep}{4pt}
\caption{Orientation invariance.
R@1 on the queries as recorded (0$^\circ$) and rotated by 30$^\circ$ and 90$^\circ$ about a random horizontal axis, database as recorded.
Best per column in bold.
``leveled'': every scan leveled with its ground-truth vertical, on YUTO with the known mount.
HeLiPR inter-session: Town03 queries against the Town01 database, both VLP-16.}
\label{tab:tilt}
\begin{tabular}{l ccc G ccc G ccc G ccc G ccc G ccc}
\toprule
& \multicolumn{3}{cG}{Newer College} & \multicolumn{3}{cG}{Oxford forests} & \multicolumn{3}{cG}{HeLiPR} & \multicolumn{3}{cG}{YUTO} & \multicolumn{3}{cG}{KITTI 00} & \multicolumn{3}{c}{\makebox[0pt]{HeLiPR inter-session}} \\
\cmidrule(r{\heatgap}){2-4}\cmidrule(r{\heatgap}){5-7}\cmidrule(r{\heatgap}){8-10}\cmidrule(r{\heatgap}){11-13}\cmidrule(r{\heatgap}){14-16}\cmidrule{17-19}
Method & 0$^\circ$ & 30$^\circ$ & 90$^\circ$ & 0$^\circ$ & 30$^\circ$ & 90$^\circ$ & 0$^\circ$ & 30$^\circ$ & 90$^\circ$ & 0$^\circ$ & 30$^\circ$ & 90$^\circ$ & 0$^\circ$ & 30$^\circ$ & 90$^\circ$ & 0$^\circ$ & 30$^\circ$ & 90$^\circ$ \\
\midrule
\method{} (ours) & \heat{94}\textbf{.935} & \heat{92}\textbf{.921} & \heat{93}\textbf{.934} & \heat{90}.900 & \heat{92}.920 & \heat{88}.876 & \heat{86}\textbf{.860} & \heat{87}\textbf{.869} & \heat{87}\textbf{.867} & \heat{83}\textbf{.834} & \heat{86}\textbf{.858} & \heat{84}\textbf{.836} & \heat{96}\textbf{.957} & \heat{96}\textbf{.963} & \heat{96}\textbf{.958} & \heat{98}.979 & \heat{96}.959 & \heat{95}.948 \\
BEVPlace++~\cite{luo2025bevplacepp} & \heat{88}.884 & \heat{66}.657 & \heat{26}.256 & \heat{59}.591 & \heat{24}.235 & \heat{0}.004 & \heat{64}.639 & \heat{48}.477 & \heat{0}.004 & \heat{74}.738 & \heat{52}.520 & \heat{10}.103 & \heat{93}.933 & \heat{91}.910 & \heat{0}.003 & \heat{86}.859 & \heat{68}.679 & \heat{0}.004 \\
BEVPlace++, our aug. & \heat{91}.912 & \heat{78}.782 & \heat{32}.322 & \heat{73}.727 & \heat{49}.494 & \heat{8}.079 & \heat{81}.813 & \heat{78}.776 & \heat{4}.041 & \heat{83}.832 & \heat{72}.716 & \heat{10}.098 & \heat{91}.911 & \heat{91}.905 & \heat{5}.053 & \heat{97}.970 & \heat{94}.936 & \heat{4}.043 \\
BEVPlace++, our aug., re-rank & \heat{92}.915 & \heat{86}.861 & \heat{34}.343 & \heat{90}.896 & \heat{62}.617 & \heat{7}.075 & \heat{84}.842 & \heat{79}.794 & \heat{5}.046 & \heat{75}.748 & \heat{66}.663 & \heat{14}.139 & \heat{91}.911 & \heat{90}.902 & \heat{7}.068 & \heat{99}.990 & \heat{97}.970 & \heat{5}.055 \\
BEVPlace++, our aug., re-rank, leveled & \heat{93}.931 & \heat{92}.920 & \heat{92}.922 & \heat{94}\textbf{.937} & \heat{94}\textbf{.937} & \heat{94}\textbf{.941} & \heat{84}.841 & \heat{84}.841 & \heat{84}.840 & \heat{79}.790 & \heat{82}.816 & \heat{78}.776 & \heat{91}.912 & \heat{91}.914 & \heat{91}.914 & \heat{99}\textbf{.991} & \heat{99}\textbf{.991} & \heat{99}\textbf{.991} \\
HOTFLoc++~\cite{griffiths2026hotflocpp} & \heat{79}.794 & \heat{32}.319 & \heat{19}.195 & \heat{64}.638 & \heat{25}.254 & \heat{6}.058 & \heat{56}.562 & \heat{7}.066 & \heat{0}.004 & \heat{52}.524 & \heat{0}.002 & \heat{0}.002 & \heat{90}.898 & \heat{5}.054 & \heat{2}.017 & \heat{84}.841 & \heat{11}.114 & \heat{1}.012 \\
HOTFLoc++, re-rank & \heat{77}.774 & \heat{37}.374 & \heat{16}.156 & \heat{54}.540 & \heat{27}.274 & \heat{7}.069 & \heat{66}.655 & \heat{14}.143 & \heat{0}.004 & \heat{46}.460 & \heat{1}.009 & \heat{0}.001 & \heat{92}.921 & \heat{11}.113 & \heat{1}.012 & \heat{90}.895 & \heat{29}.292 & \heat{1}.010 \\
ImLPR~\cite{jung2025imlpr} & \heat{84}.837 & \heat{59}.592 & \heat{19}.193 & \heat{43}.433 & \heat{14}.139 & \heat{1}.014 & \heat{64}.638 & \heat{3}.031 & \heat{1}.005 & \heat{79}.794 & \heat{11}.109 & \heat{0}.002 & \heat{87}.867 & \heat{1}.008 & \heat{0}.000 & \heat{86}.858 & \heat{4}.045 & \heat{0}.005 \\
LoGG3D-Net~\cite{vidanapathirana2022logg3d} & \heat{68}.684 & \heat{21}.211 & \heat{14}.142 & \heat{51}.510 & \heat{15}.152 & \heat{6}.056 & \heat{49}.492 & \heat{2}.017 & \heat{0}.001 & \heat{29}.288 & \heat{0}.005 & \heat{0}.001 & \heat{90}.897 & \heat{2}.016 & \heat{1}.011 & \heat{68}.680 & \heat{2}.021 & \heat{0}.002 \\
MinkLoc3Dv2~\cite{komorowski2022minkloc3dv2} & \heat{68}.682 & \heat{28}.283 & \heat{16}.161 & \heat{46}.458 & \heat{9}.086 & \heat{5}.053 & \heat{54}.537 & \heat{7}.072 & \heat{0}.001 & \heat{61}.613 & \heat{1}.010 & \heat{0}.003 & \heat{81}.815 & \heat{5}.049 & \heat{0}.000 & \heat{85}.847 & \heat{11}.106 & \heat{0}.003 \\
MinkLoc3Dv2, our aug. & \heat{53}.534 & \heat{54}.544 & \heat{48}.476 & \heat{38}.383 & \heat{40}.396 & \heat{41}.407 & \heat{32}.316 & \heat{26}.257 & \heat{22}.221 & \heat{29}.292 & \heat{27}.275 & \heat{26}.264 & \heat{89}.885 & \heat{84}.836 & \heat{78}.783 & \heat{42}.416 & \heat{25}.247 & \heat{23}.228 \\
E2PN-GeM~\cite{lin2022se3equivariant} & \heat{65}.647 & \heat{31}.314 & \heat{30}.299 & \heat{35}.352 & \heat{11}.111 & \heat{11}.107 & \heat{33}.327 & \heat{7}.067 & \heat{7}.074 & \heat{37}.369 & \heat{4}.040 & \heat{3}.035 & \heat{85}.852 & \heat{4}.038 & \heat{3}.033 & \heat{58}.583 & \heat{8}.077 & \heat{7}.073 \\
E2PN-NetVLAD~\cite{lin2022se3equivariant} & \heat{61}.606 & \heat{27}.272 & \heat{26}.259 & \heat{29}.285 & \heat{14}.136 & \heat{12}.116 & \heat{27}.267 & \heat{7}.069 & \heat{6}.062 & \heat{20}.201 & \heat{1}.007 & \heat{1}.006 & \heat{82}.818 & \heat{2}.017 & \heat{2}.019 & \heat{43}.435 & \heat{5}.053 & \heat{5}.049 \\
BTC~\cite{yuan2024btc} & \heat{10}.098 & \heat{7}.069 & \heat{6}.062 & \heat{58}.581 & \heat{33}.327 & \heat{25}.249 & \heat{6}.061 & \heat{3}.026 & \heat{2}.023 & \heat{5}.054 & \heat{0}.000 & \heat{0}.000 & \heat{95}.950 & \heat{53}.528 & \heat{42}.423 & \heat{0}.004 & \heat{0}.000 & \heat{0}.000 \\
STD~\cite{yuan2023std} & \heat{11}.107 & \heat{12}.121 & \heat{11}.113 & \heat{24}.235 & \heat{19}.189 & \heat{23}.232 & \heat{3}.033 & \heat{2}.022 & \heat{2}.019 & \heat{3}.028 & \heat{4}.038 & \heat{3}.030 & \heat{64}.641 & \heat{51}.514 & \heat{47}.472 & \heat{3}.033 & \heat{2}.023 & \heat{2}.020
\\
\bottomrule
\end{tabular}
\end{table*}

\begin{table*}[t]
\centering\scriptsize\setlength{\tabcolsep}{3.8pt}
\caption{Comparison on the scans as recorded.
AUC and $R_{100}$, both in percent.
Best per column in bold.
NTU: horizontal or vertical sensor for database and query.
YUTO leveled: the scans leveled with the known mount.}
\label{tab:upright}
\begin{tabular}{l cc G cc G cc G cc G cc G cc G cc G cc G cc}
\toprule
& \multicolumn{2}{cG}{\makecell{Newer\\College}} & \multicolumn{2}{cG}{\makecell{Oxford\\forests}} & \multicolumn{2}{cG}{HeLiPR} & \multicolumn{2}{cG}{YUTO} & \multicolumn{2}{cG}{\makecell{YUTO\\leveled}} & \multicolumn{2}{cG}{KITTI 00} & \multicolumn{2}{cG}{NTU hh} & \multicolumn{2}{cG}{NTU vv} & \multicolumn{2}{c}{NTU hv} \\
\cmidrule(r{\heatgap}){2-3}\cmidrule(r{\heatgap}){4-5}\cmidrule(r{\heatgap}){6-7}\cmidrule(r{\heatgap}){8-9}\cmidrule(r{\heatgap}){10-11}\cmidrule(r{\heatgap}){12-13}\cmidrule(r{\heatgap}){14-15}\cmidrule(r{\heatgap}){16-17}\cmidrule{18-19}
Method & \hd{AUC} & \hd{$R_{100}$} & \hd{AUC} & \hd{$R_{100}$} & \hd{AUC} & \hd{$R_{100}$} & \hd{AUC} & \hd{$R_{100}$} & \hd{AUC} & \hd{$R_{100}$} & \hd{AUC} & \hd{$R_{100}$} & \hd{AUC} & \hd{$R_{100}$} & \hd{AUC} & \hd{$R_{100}$} & \hd{AUC} & \hd{$R_{100}$} \\
\midrule
\method{} (ours) & \heat{96}\textbf{96.3} & \heat{73}\textbf{73.2} & \heat{93}\textbf{93.4} & \heat{77}\textbf{77.2} & \heat{83}\textbf{83.1} & \heat{45}\textbf{44.6} & \heat{84}\textbf{84.2} & \heat{66}\textbf{65.9} & \heat{85}\textbf{84.9} & \heat{67}\textbf{66.8} & \heat{92}92.5 & \heat{84}84.2 & \heat{93}\textbf{92.5} & \heat{61}\textbf{60.6} & \heat{70}\textbf{69.9} & \heat{19}\textbf{18.5} & \heat{20}20.1 & \heat{1}\textbf{0.5} \\
BEVPlace++~\cite{luo2025bevplacepp} & \heat{88}87.5 & \heat{24}24.0 & \heat{47}47.5 & \heat{12}11.7 & \heat{53}53.5 & \heat{23}23.5 & \heat{71}70.9 & \heat{22}22.5 & \heat{76}76.2 & \heat{49}49.3 & \heat{94}93.5 & \heat{83}82.7 & \heat{81}81.5 & \heat{23}22.9 & \heat{67}66.6 & \heat{14}13.8 & \heat{16}16.3 & \heat{0}0.0 \\
BEVPlace++, our aug. & \heat{90}90.2 & \heat{46}46.2 & \heat{56}55.9 & \heat{18}17.9 & \heat{79}79.2 & \heat{28}27.8 & \heat{70}69.7 & \heat{35}34.8 & \heat{73}72.8 & \heat{35}34.6 & \heat{94}93.5 & \heat{82}82.0 & \heat{80}80.4 & \heat{23}22.7 & \heat{65}64.9 & \heat{11}11.5 & \heat{20}20.1 & \heat{0}0.1 \\
BEVPlace++, our aug., re-rank & \heat{92}91.6 & \heat{57}57.3 & \heat{61}61.0 & \heat{19}19.1 & \heat{78}78.2 & \heat{26}25.9 & \heat{69}69.4 & \heat{38}37.6 & \heat{73}73.0 & \heat{31}31.3 & \heat{93}93.1 & \heat{81}81.4 & \heat{81}81.4 & \heat{21}20.7 & \heat{65}65.0 & \heat{10}10.4 & \heat{21}20.6 & \heat{0}0.1 \\
BEVPlace++, our aug., re-rank, leveled & \heat{92}91.6 & \heat{61}61.1 & \heat{84}83.7 & \heat{41}41.0 & \heat{77}77.3 & \heat{28}27.5 & \heat{73}73.0 & \heat{31}31.3 & \heat{73}73.0 & \heat{31}31.3 & \heat{93}93.2 & \heat{81}80.9 & \heat{81}81.1 & \heat{19}19.2 & \heat{66}65.9 & \heat{13}12.7 & \heat{21}\textbf{20.8} & \heat{0}0.1 \\
HOTFLoc++~\cite{griffiths2026hotflocpp} & \heat{84}83.6 & \heat{23}23.3 & \heat{59}59.0 & \heat{14}14.2 & \heat{45}45.2 & \heat{12}11.6 & \heat{32}31.6 & \heat{5}4.9 & \heat{70}70.4 & \heat{34}33.9 & \heat{90}89.8 & \heat{46}45.7 & \heat{66}66.1 & \heat{6}5.8 & \heat{55}54.5 & \heat{5}5.1 & \heat{16}16.3 & \heat{0}0.4 \\
HOTFLoc++, re-rank & \heat{72}71.6 & \heat{27}27.0 & \heat{51}51.3 & \heat{13}13.1 & \heat{66}65.9 & \heat{15}15.2 & \heat{14}13.5 & \heat{0}0.2 & \heat{61}61.2 & \heat{14}14.4 & \heat{95}95.3 & \heat{86}\textbf{85.9} & \heat{75}74.8 & \heat{15}15.2 & \heat{59}59.3 & \heat{5}4.9 & \heat{16}16.0 & \heat{0}0.1 \\
ImLPR~\cite{jung2025imlpr} & \heat{84}84.3 & \heat{44}44.3 & \heat{44}43.6 & \heat{15}14.9 & \heat{56}56.4 & \heat{27}27.2 & \heat{76}76.2 & \heat{41}41.0 & \heat{68}68.2 & \heat{35}34.8 & \heat{88}87.6 & \heat{74}74.5 & \heat{74}73.8 & \heat{18}18.3 & \heat{65}64.9 & \heat{15}14.6 & \heat{13}13.3 & \heat{0}0.1 \\
LoGG3D-Net~\cite{vidanapathirana2022logg3d} & \heat{64}63.7 & \heat{11}11.1 & \heat{42}42.1 & \heat{9}8.6 & \heat{36}36.2 & \heat{6}6.0 & \heat{9}9.4 & \heat{0}0.2 & \heat{40}40.4 & \heat{12}11.5 & \heat{90}90.2 & \heat{41}40.9 & \heat{60}60.3 & \heat{4}4.5 & \heat{48}47.8 & \heat{2}1.9 & \heat{15}14.8 & \heat{0}0.1 \\
MinkLoc3Dv2~\cite{komorowski2022minkloc3dv2} & \heat{61}61.0 & \heat{8}7.8 & \heat{35}35.5 & \heat{2}1.9 & \heat{38}38.1 & \heat{7}7.3 & \heat{23}22.7 & \heat{0}0.2 & \heat{34}33.8 & \heat{0}0.2 & \heat{91}91.4 & \heat{53}52.9 & \heat{61}61.3 & \heat{9}9.4 & \heat{54}53.8 & \heat{4}3.6 & \heat{16}16.0 & \heat{0}0.1 \\
MinkLoc3Dv2, our aug. & \heat{38}38.4 & \heat{1}0.8 & \heat{23}22.9 & \heat{1}1.0 & \heat{11}10.6 & \heat{0}0.0 & \heat{5}5.5 & \heat{0}0.0 & \heat{6}6.4 & \heat{0}0.2 & \heat{64}64.2 & \heat{1}0.6 & \heat{51}51.1 & \heat{1}0.8 & \heat{42}41.5 & \heat{2}2.0 & \heat{17}17.2 & \heat{0}0.0 \\
E2PN-GeM~\cite{lin2022se3equivariant} & \heat{61}61.5 & \heat{8}8.0 & \heat{31}31.0 & \heat{1}0.7 & \heat{17}16.9 & \heat{1}0.8 & \heat{7}6.9 & \heat{0}0.0 & \heat{8}8.0 & \heat{1}0.7 & \heat{87}86.6 & \heat{53}53.0 & \heat{59}59.3 & \heat{6}6.1 & \heat{46}45.9 & \heat{5}4.8 & \heat{17}17.3 & \heat{0}0.1 \\
E2PN-NetVLAD~\cite{lin2022se3equivariant} & \heat{45}44.6 & \heat{1}1.3 & \heat{27}27.4 & \heat{0}0.1 & \heat{11}11.5 & \heat{1}0.5 & \heat{1}1.4 & \heat{0}0.0 & \heat{2}2.5 & \heat{0}0.0 & \heat{85}84.8 & \heat{42}41.6 & \heat{53}53.5 & \heat{3}2.9 & \heat{42}42.2 & \heat{3}2.5 & \heat{17}16.9 & \heat{0}0.1 \\
BTC~\cite{yuan2024btc} & \heat{8}7.8 & \heat{3}2.6 & \heat{56}56.0 & \heat{5}5.1 & \heat{2}2.1 & \heat{0}0.5 & \heat{5}5.2 & \heat{4}4.2 & \heat{5}5.0 & \heat{2}1.6 & \heat{98}\textbf{97.9} & \heat{77}77.4 & \heat{0}0.4 & \heat{0}0.1 & \heat{1}0.9 & \heat{0}0.2 & \heat{0}0.0 & \heat{0}0.0 \\
STD~\cite{yuan2023std} & \heat{6}6.2 & \heat{1}1.0 & \heat{25}24.7 & \heat{4}4.3 & \heat{3}2.7 & \heat{1}0.9 & \heat{2}1.8 & \heat{0}0.2 & \heat{2}2.3 & \heat{0}0.4 & \heat{70}70.3 & \heat{22}21.7 & \heat{1}1.3 & \heat{0}0.3 & \heat{1}0.8 & \heat{0}0.2 & \heat{0}0.1 & \heat{0}0.0
\\
\bottomrule
\end{tabular}
\end{table*}

\subsection{Results}
\label{sec:results}

\textbf{Orientation invariance.}
\method{} is flat under rotation (\cref{tab:tilt}).
In every setting, its R@1 stays within 0.031 of its value on the scans as recorded, while every released learned model that we tested collapses at 90$^\circ$.
This includes E2PN, whose equivariance holds only up to a discretization of the rotation group~\cite{zhu2023e2pn}, and whose released preprocessing crops the scan to an axis-aligned cube.
The strongest baseline under rotation is the leveled BEVPlace++, as leveling undoes the rotation.
Within a session, \method{} is ahead of it or on par everywhere but on the Oxford forests, without needing the vertical.
There, \method{} is behind in the mean over the two sequences, but ahead over their pooled queries as recorded (\cref{tab:realtilt}).
In the inter-session test, the comparison reverses.
The re-ranked BEVPlace++ is about 0.01 ahead on the scans as recorded, and the leveled one stays ahead at every rotation.

\begin{figure}[t]
  \centering
  \includegraphics[width=\columnwidth]{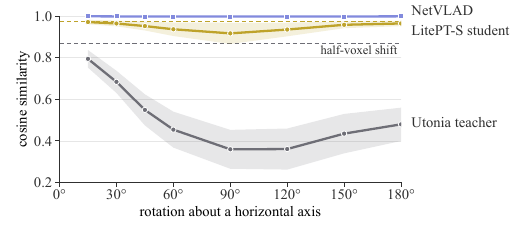}
  \caption{\looseness=-1 \textbf{Features under rotation.}
  Cosine similarity between the features of each point in a scan and in the same scan rotated about a horizontal axis, as mean and standard deviation over 35 scans in total of Newer College, the Oxford forests, HeLiPR, and NTU VIRAL.
  We take the student's features after the projector, in the teacher's space.
  NetVLAD: the student's global descriptor of the two scans.
  Dashed: a half-voxel shift without rotation, for each model in its color.}
  \label{fig:invariance}
\end{figure}

\textbf{Feature invariance.}
The invariance lies in the point features (\cref{fig:invariance}).
Rotating a scan regroups its points into different voxels, which alone changes the features, as a half-voxel shift without rotation shows.
The student stays close to the value of this shift at every angle, while the teacher falls far below its own.
The student's global descriptor barely moves, yet its R@1 drops under rotation (``NetVLAD only'' in \cref{tab:abl}).
We attribute this drop to revisits that are only slightly closer to the query than a wrong place, so that a small movement of the descriptor swaps the two.
The revisit stays in the shortlist, whose recall at 25 is the ceiling of the verifier (``shortlist ceiling''), and the verifier recovers it.

\begin{table}[t]
\centering\scriptsize\setlength{\tabcolsep}{2pt}
\caption{Real tilts.
R@1 on the scans as recorded, in thirds of the queries split by the tilt between a query and its nearest revisit, the angle between their vertical axes in the ground truth.
The split is per sequence, then pooled.
Opposite direction: headings more than 120$^\circ$ apart.
Best per column in bold.}
\label{tab:realtilt}
\begin{tabular}{l ccc ccc ccc}
\toprule
& \multicolumn{3}{c}{Newer College} & \multicolumn{3}{c}{Oxford forests} & \multicolumn{3}{c}{HeLiPR} \\
& \multicolumn{3}{c}{max 19.7$^\circ$} & \multicolumn{3}{c}{max 27.5$^\circ$} & \multicolumn{3}{c}{max 6.0$^\circ$} \\
\cmidrule(lr){2-4}\cmidrule(lr){5-7}\cmidrule(lr){8-10}
Tilt third & low & mid & high & low & mid & high & low & mid & high \\
\midrule
median tilt ($^\circ$) & 1.8 & 3.8 & 6.7 & 3.9 & 9.0 & 14.7 & 1.5 & 2.6 & 3.5 \\
opposite direction (\%) & 28 & 37 & 47 & 13 & 53 & 77 & 51 & 66 & 99 \\
\midrule
\method{} (ours) & \textbf{.979} & .921 & \textbf{.925} & \textbf{.980} & .970 & \textbf{.869} & \textbf{.991} & \textbf{.876} & \textbf{.706} \\
\makecell[l]{BEVPlace++, our aug.,\\re-rank, leveled} & .950 & \textbf{.935} & .921 & .975 & \textbf{.980} & .794 & .986 & .847 & .684
\\
\bottomrule
\end{tabular}
\end{table}

\textbf{Real tilts.}
The measured tilts between a query and its revisit are moderate, and they come with a change of view that also lowers recall (\cref{tab:realtilt}).
They reach at most 27.5$^\circ$, on the Oxford forests.
Of the other datasets, KITTI 00 is nearly level, the ground truth of NTU VIRAL has no orientation, and we did not use the ground-truth orientation of YUTO.
Both \method{} and the leveled BEVPlace++ lose recall from the least to the most tilted third.
\method{} loses less on the Oxford forests, where the tilts are largest, and more on Newer College.
A tilted sensor leans the other way on the way back, so the most tilted third holds the most opposite-direction revisits.
On HeLiPR, which is nearly level, it holds almost only such revisits, and recall drops even more.
The table thus does not separate the tilt from the direction of the revisit.

\textbf{Comparison on the scans as recorded.}
\method{} has the best AUC and $R_{100}$ everywhere but on KITTI 00 and NTU hv (\cref{tab:upright}).
The margin is widest in $R_{100}$, the recall that remains when no wrong answer is accepted, with 12 to 38 points over the best baseline on Newer College, the Oxford forests, HeLiPR, YUTO, and NTU hh.
BTC, HOTFLoc++ with re-ranking, and every BEVPlace++ variant have a higher AUC on KITTI 00, but \method{} has the best R@1 there (\cref{tab:tilt}).
Leveling helps BEVPlace++ most on the Oxford forests, where the backpack tilts.
Leveled, it has the best R@1 there, but an AUC and an $R_{100}$ far below those of \method{}.
On YUTO and NTU vv, both visits share the tilted mount, so these settings test each method away from the upright frame rather than under a change of orientation.
Leveling the YUTO scans with the known mount, which \method{} does not need, raises the AUC of most baselines, HOTFLoc++ and LoGG3D-Net above all.
On NTU hv, our only setting in which the two visits are 90$^\circ$ apart in the data, no method recognizes places.
Leveling does not help BEVPlace++ there, which suggests that the limit is the small field of view that the two sensors share, a ring around the drone and a slice across it, rather than the orientation.

\begin{table}[t]
\centering\scriptsize\setlength{\tabcolsep}{2pt}
\caption{Ablation.
AUC/R@1 on the scans as recorded, and R@1 at 90$^\circ$.}
\label{tab:abl}
\begin{tabular}{l ccc cc}
\toprule
& \multicolumn{3}{c}{as recorded, AUC/R@1} & \multicolumn{2}{c}{90$^\circ$, R@1} \\
\cmidrule(lr){2-4}\cmidrule(lr){5-6}
& \makecell{Newer\\College} & \makecell{Oxford\\forests} & HeLiPR & \makecell{Newer\\College} & KITTI 00 \\
\midrule
\multicolumn{6}{l}{\emph{(a) features, descriptors, shortlist}} \\
teacher + NetVLAD & 63.9/.680 & 20.2/.312 & 29.8/.387 & .157 & .007 \\
no distillation & 23.9/.334 & 7.2/.135 & 4.0/.135 & .271 & .060 \\
no sensor masks & 50.1/.598 & 35.0/.513 & 34.0/.528 & .459 & .953 \\
NetVLAD only & 75.8/.786 & 48.4/.597 & 45.0/.587 & .663 & .907 \\
+ verifier, MLP features & 93.7/.905 & 59.7/.775 & 76.9/.839 & .894 & .907 \\
+ shell-context matching & 96.1/.934 & 93.1/.907 & 83.3/.857 & .930 & .942 \\
shell-context second list = ours & 96.3/.935 & 93.4/.900 & 83.1/.860 & .934 & .958 \\
ours without the second list & 95.1/.885 & 93.0/.902 & 79.8/.797 & .880 & .933 \\
ours on BEVPlace++'s shortlist & 96.1/.933 & 94.1/.908 & 82.3/.854 & .546 & .200 \\
run spread & 0.2/.007 & 2.1/.020 & 1.3/.007 & .006 & .017
\\
\midrule
\multicolumn{6}{l}{\emph{(b) verifier}} \\
mutual-match count & 93.1/.905 & 85.2/.856 & 65.2/.831 & .888 & .960 \\
spectral $\lambda$ & 96.0/.921 & 94.4/.903 & 82.9/.857 & .893 & .951 \\
$\lambda\cdot\mathrm{vis}^2$ & 96.1/.936 & 93.5/.899 & 83.1/.862 & .931 & .957 \\
$\lambda\cdot\mathrm{overlap}\cdot\mathrm{vis}^2$ = ours & 96.3/.935 & 93.4/.900 & 83.1/.860 & .934 & .958 \\
shortlist ceiling, R@25 & --/.984 & --/.975 & --/.888 & .992 & .973
\\
\midrule
\multicolumn{6}{l}{\emph{(c) baselines without and with our augmentation}} \\
BEVPlace++, KITTI 03--10 & 82.3/.927 & 58.8/.754 & 50.3/.543 & .198 & .009 \\
BEVPlace++, our aug. & 90.2/.912 & 55.9/.727 & 79.2/.813 & .322 & .053 \\
LoGG3D-Net, released & 63.7/.684 & 42.1/.510 & 36.2/.492 & .142 & .011 \\
LoGG3D-Net, our aug. & 51.6/.640 & 29.9/.399 & 5.6/.219 & .556 & .693
\\
\bottomrule
\end{tabular}
\end{table}

\textbf{Ablation.}
Neither the frozen teacher nor augmentation alone gives both invariance and accuracy (\cref{tab:abl}(a)).
The first three rows use the global descriptor alone, so they compare with the ``NetVLAD only'' row.
Our head trained on the frozen teacher's features of upright scans collapses under rotation, and is behind the student's even on the scans as recorded.
Without distillation, the student and the head trained end to end with the triplet loss under our augmentation learn almost nothing in the one schedule that we tried.
A student distilled without sensor masks is ahead of the full student at 90$^\circ$ on KITTI 00, its training sensor, but far behind it elsewhere.

On the scans as recorded, our lead comes from the verifier, and under rotation from the invariant retrieval.
Verifying a shortlist that we build and match with MLP features brings a large gain over the global descriptor alone on Newer College and HeLiPR, but the forests stay far behind.
Matching shell-context descriptors instead closes this gap and raises recall in every column by more than the run spread.
For these two rows, we verify the same shortlist with the same settings, and change only the matched descriptors.
The shell-context second list changes little, but lets one descriptor serve retrieval and verification.
Without the second list, on the top 25 of the global descriptor alone, recall drops everywhere but in the forests, most on HeLiPR.
On the top 25 of BEVPlace++ with our augmentation, the verifier is on par with \method{} as recorded, but collapses under rotation.

\looseness=-1 In \cref{tab:abl}(b), we rank the shortlist of \method{} by parts of its score.
The mutual-match count and the spectral $\lambda$ bring almost all of the improvement over ``NetVLAD only'', in line with SpectralGV~\cite{vidanapathirana2023spectralgv}.
The free-space term matters only on Newer College, and the overlap term nowhere beyond the run spread.

Under our augmentation, the baselines do not reach both invariance and accuracy (\cref{tab:abl}(c)).
LoGG3D-Net, like MinkLoc3Dv2 in \cref{tab:tilt}, gains tolerance to rotation but loses accuracy on the zero-shot datasets as recorded, although their retraining also changes the data and the schedule.
BEVPlace++ gains accuracy on HeLiPR but does not recover under rotation, which we attribute to its bird's-eye view.

\begin{table}[t]
\centering\scriptsize\setlength{\tabcolsep}{1.5pt}
\caption{Cost on an Intel Core i9-14900KF with an NVIDIA GeForce RTX~5090.
Median per-query time, GPU memory, and storage per scan, the last two on KITTI 00.
In parentheses: the medians of description / retrieval / verification.}
\label{tab:cost}
\begin{tabular}{l r r r r}
\toprule
Method & KITTI 00 (ms) & Town03 (ms) & GPU MiB & kB/scan \\
\midrule
\method{} (ours) & 149 (98 / 2 / 47) & 84 & 8\,576 & 1\,290 \\
\method{}, NetVLAD only & 92 & 34 & 1\,194 & 1 \\
BEVPlace++, our aug., re-rank & 73 (60 / 1 / 12) & 31 & 680 & 113 \\
HOTFLoc++, re-rank & 114 (30 / 0 / 84) & 101 & 1\,219 & 1\,519 \\
HOTFLoc++ & 30 & 27 & 1\,219 & 1 \\
ImLPR & 580 & 104 & 399 & 33 \\
LoGG3D-Net & 38 & 28 & 467 & 1 \\
E2PN-GeM & 13 & 11 & 1\,604 & 1 \\
MinkLoc3Dv2 & 12 & 10 & 29 & 1 \\
BTC (CPU) & 13 & 3 & -- & 337 \\
LoGG3D-Net + SpectralGV & 10\,201 & 4\,100 & 2\,625 & 646 \\
\bottomrule
\end{tabular}
\end{table}

\textbf{Cost.}
\looseness=-1 \method{} runs online on a desktop GPU, at the cost of memory (\cref{tab:cost}).
Against the full database of KITTI 00, 4\,541 scans, it needs 149\,ms per query, and 84\,ms on HeLiPR's 16-beam Town03.
At 10\,Hz, \method{} thus processes every scan of the 16-beam sensor and every second scan of the 64-beam one.
The database holds everything that the verifier reads from a candidate, which takes 1.3\,MB per scan, 11 times as much as BEVPlace++.
We keep it on the GPU, where \method{} uses 13 times the memory of BEVPlace++.
This memory grows linearly with the database.
We did not measure \method{} on the embedded computers of handheld and aerial platforms.

\begin{table}[t]
\centering\scriptsize\setlength{\tabcolsep}{3pt}
\caption{Pose accuracy.
Median translation error (m), median rotation error ($^\circ$), and success rate ($<1$\,m and $<5^\circ$) on the $n$ queries that both methods recognize.
BEVPlace++: our aug., re-rank, leveled in the last row.
Best in bold.}
\label{tab:pose}
\begin{tabular}{l r ccc ccc}
\toprule
& & \multicolumn{3}{c}{BEVPlace++} & \multicolumn{3}{c}{\method{}} \\
\cmidrule(lr){3-5}\cmidrule(lr){6-8}
Data & $n$ & transl. & rot. & succ. & transl. & rot. & succ. \\
\midrule
Newer College & 759 & 0.15 & 0.92 & .917 & \textbf{0.06} & \textbf{0.65} & \textbf{.972} \\
HeLiPR Town03 & 1\,816 & \textbf{0.34} & 0.20 & .956 & 0.35 & \textbf{0.14} & \textbf{.968} \\
KITTI 00 & 864 & 0.49 & 0.24 & .917 & \textbf{0.47} & \textbf{0.21} & \textbf{.931} \\
KITTI 00 at 90$^\circ$, 6-DoF & 867 & 0.81 & \textbf{0.25} & .775 & \textbf{0.78} & 0.32 & \textbf{.785}
\\
\bottomrule
\end{tabular}
\end{table}

\textbf{Pose.}
On Newer College, the pose that the verifier returns has less than half the translation error of the re-ranked BEVPlace++ (\cref{tab:pose}).
BEVPlace++ estimates only $x$, $y$, and heading, so we report planar errors on the scans as recorded.
Its rigid fit to the matches on the bird's-eye view has no ICP refinement, unlike ours.
On the vehicle data, the two are on par.
At 90$^\circ$ on KITTI 00, the ground truth itself limits the 6-DoF errors of both, as we measured its height to differ by decimeters between two passes of the same road.
There, \method{} is slightly better than the leveled BEVPlace++ in translation and success, while BEVPlace++, whose roll and pitch come from the ground truth, is better in rotation.
\section{Conclusion}
\label{sec:conclusion}
We put the orientation invariance of LiDAR place recognition into the point features themselves.
We train a student to reproduce the features of a 3D foundation model for the upright scan from any orientation.
The descriptors and the verifier that we build on the student need no inertial unit and no ground plane.
The recall of \method{} stays flat when we rotate the scans onto their side.
Pooling the features in concentric shells is what makes the verification work in forests.
The point and voxel networks that we retrained under rotations gain tolerance to rotation, but lose zero-shot accuracy on the scans as recorded.
Leveled with the ground-truth vertical, BEVPlace++ no longer loses recall under rotation.
Within a session, it stays behind \method{} on most datasets, and it is ahead in our one inter-session test.
No method, ours included, recognizes places between the horizontal and the vertical sensor of the same drone.
The cost of \method{} is GPU memory and storage for the verifier, and reducing them is the next step.

\bibliographystyle{IEEEtran}

\begin{thebibliography}{10}
\providecommand{\url}[1]{#1}
\csname url@samestyle\endcsname
\providecommand{\newblock}{\relax}
\providecommand{\bibinfo}[2]{#2}
\providecommand{\BIBentrySTDinterwordspacing}{\spaceskip=0pt\relax}
\providecommand{\BIBentryALTinterwordstretchfactor}{4}
\providecommand{\BIBentryALTinterwordspacing}{\spaceskip=\fontdimen2\font plus
\BIBentryALTinterwordstretchfactor\fontdimen3\font minus
  \fontdimen4\font\relax}
\providecommand{\BIBforeignlanguage}[2]{{%
\expandafter\ifx\csname l@#1\endcsname\relax
\typeout{** WARNING: IEEEtran.bst: No hyphenation pattern has been}%
\typeout{** loaded for the language `#1'. Using the pattern for}%
\typeout{** the default language instead.}%
\else
\language=\csname l@#1\endcsname
\fi
#2}}
\providecommand{\BIBdecl}{\relax}
\BIBdecl

\bibitem{vidanapathirana2022logg3d}
K.~Vidanapathirana, M.~Ramezani, P.~Moghadam, S.~Sridharan, and C.~Fookes,
  ``{LoGG3D-Net}: Locally guided global descriptor learning for {3D} place
  recognition,'' in \emph{Proc. IEEE Int. Conf. Robot. Autom. (ICRA)}, 2022.

\bibitem{ma2022overlaptransformer}
J.~Ma, J.~Zhang, J.~Xu, R.~Ai, W.~Gu, and X.~Chen, ``{OverlapTransformer}: An
  efficient and yaw-angle-invariant transformer network for {LiDAR}-based place
  recognition,'' \emph{IEEE Robot. Autom. Lett.}, vol.~7, no.~3, pp.
  6958--6965, 2022.

\bibitem{geiger2012kitti}
A.~Geiger, P.~Lenz, and R.~Urtasun, ``Are we ready for autonomous driving? {The
  KITTI} vision benchmark suite,'' in \emph{Proc. IEEE Conf. Comput. Vis.
  Pattern Recognit. (CVPR)}, 2012.

\bibitem{ramezani2020newercollege}
M.~Ramezani, Y.~Wang, M.~Camurri, D.~Wisth, M.~Mattamala, and M.~Fallon, ``The
  {Newer College} dataset: Handheld {LiDAR}, inertial and vision with ground
  truth,'' in \emph{Proc. IEEE/RSJ Int. Conf. Intell. Robots Syst. (IROS)},
  2020, pp. 4353--4360.

\bibitem{oh2024forests}
H.~Oh, N.~Chebrolu, M.~Mattamala, L.~Frei{\ss}muth, and M.~Fallon, ``Evaluation
  and deployment of {LiDAR}-based place recognition in dense forests,'' in
  \emph{Proc. IEEE/RSJ Int. Conf. Intell. Robots Syst. (IROS)}, 2024.

\bibitem{nguyen2022ntuviral}
T.-M. Nguyen, S.~Yuan, M.~Cao, Y.~Lyu, T.~H. Nguyen, and L.~Xie, ``{NTU VIRAL}:
  A visual-inertial-ranging-lidar dataset, from an aerial vehicle viewpoint,''
  \emph{Int. J. Robot. Res.}, vol.~41, no.~3, pp. 270--280, 2022.

\bibitem{zhang2025yuto}
Y.~Zhang, S.~Ahmadi, J.~Kang, Z.~Arjmandi, and G.~Sohn, ``{YUTO MMS}: A
  comprehensive {SLAM} dataset for urban mobile mapping with tilted {LiDAR} and
  panoramic camera integration,'' \emph{Int. J. Robot. Res.}, vol.~44, no.~1,
  pp. 3--21, 2025.

\bibitem{luo2025bevplacepp}
L.~Luo \emph{et~al.}, ``{BEVPlace++}: Fast, robust, and lightweight {LiDAR}
  global localization for autonomous ground vehicles,'' \emph{IEEE Trans.
  Robot.}, vol.~41, pp. 4479--4498, 2025.

\bibitem{jung2025imlpr}
M.~Jung, L.~F.~T. Fu, M.~Fallon, and A.~Kim, ``{ImLPR}: Image-based {LiDAR}
  place recognition using vision foundation models,'' in \emph{Proc. Conf.
  Robot Learn. (CoRL)}, 2025.

\bibitem{kim2018scancontext}
G.~Kim and A.~Kim, ``Scan context: Egocentric spatial descriptor for place
  recognition within {3D} point cloud map,'' in \emph{Proc. IEEE/RSJ Int. Conf.
  Intell. Robots Syst. (IROS)}, 2018.

\bibitem{komorowski2022minkloc3dv2}
J.~Komorowski, ``Improving point cloud based place recognition with
  ranking-based loss and large batch training,'' in \emph{Proc. Int. Conf.
  Pattern Recognit. (ICPR)}, 2022.

\bibitem{griffiths2026hotflocpp}
E.~Griffiths, M.~Haghighat, S.~Denman, C.~Fookes, and M.~Ramezani,
  ``{HOTFLoc++}: End-to-end hierarchical {LiDAR} place recognition, re-ranking,
  and {6-DoF} metric localisation in forests,'' \emph{IEEE Robot. Autom.
  Lett.}, vol.~11, no.~7, pp. 7860--7867, 2026.

\bibitem{yuan2023std}
C.~Yuan, J.~Lin, Z.~Zou, X.~Hong, and F.~Zhang, ``{STD}: Stable triangle
  descriptor for {3D} place recognition,'' in \emph{Proc. IEEE Int. Conf.
  Robot. Autom. (ICRA)}, 2023.

\bibitem{yuan2024btc}
C.~Yuan, J.~Lin, Z.~Liu, H.~Wei, X.~Hong, and F.~Zhang, ``{BTC}: A binary and
  triangle combined descriptor for {3-D} place recognition,'' \emph{IEEE Trans.
  Robot.}, vol.~40, pp. 1580--1599, 2024.

\bibitem{lin2022se3equivariant}
C.~E. Lin, J.~Song, R.~Zhang, M.~Zhu, and M.~Ghaffari, ``{SE(3)}-equivariant
  point cloud-based place recognition,'' in \emph{Proc. Conf. Robot Learn.
  (CoRL)}, 2022.

\bibitem{zhu2023e2pn}
M.~Zhu, M.~Ghaffari, W.~A. Clark, and H.~Peng, ``{E2PN}: Efficient
  {SE(3)}-equivariant point network,'' in \emph{Proc. IEEE/CVF Conf. Comput.
  Vis. Pattern Recognit. (CVPR)}, 2023.

\bibitem{tian2024vninet}
G.~Tian \emph{et~al.}, ``{VNI-Net}: Vector neurons-based rotation-invariant
  descriptor for {LiDAR} place recognition,'' \emph{ISPRS J. Photogramm. Remote
  Sens.}, vol. 218, pp. 506--517, 2024.

\bibitem{hao2024rianet}
W.~Hao, W.~Zhang, and H.~Su, ``{RIA-Net}: Rotation invariant aware {3D} point
  cloud for large-scale place recognition,'' \emph{IEEE Robot. Autom. Lett.},
  vol.~9, no.~6, pp. 5014--5021, 2024.

\bibitem{yang2025raloc}
Y.~Yang \emph{et~al.}, ``{RALoc}: Enhancing outdoor {LiDAR} localization via
  rotation awareness,'' in \emph{Proc. IEEE/CVF Int. Conf. Comput. Vis.
  (ICCV)}, 2025.

\bibitem{wu2025sonata}
X.~Wu \emph{et~al.}, ``Sonata: Self-supervised learning of reliable point
  representations,'' in \emph{Proc. IEEE/CVF Conf. Comput. Vis. Pattern
  Recognit. (CVPR)}, 2025.

\bibitem{zhang2025concerto}
Y.~Zhang \emph{et~al.}, ``Concerto: Joint {2D}-{3D} self-supervised learning
  emerges spatial representations,'' in \emph{Adv. Neural Inf. Process. Syst.
  (NeurIPS)}, 2025.

\bibitem{zhang2026utonia}
Y.~Zhang \emph{et~al.}, ``Utonia: Toward one encoder for all point clouds,'' in
  \emph{Proc. Int. Conf. Mach. Learn. (ICML)}, 2026.

\bibitem{jung2024helipr}
M.~Jung, W.~Yang, D.~Lee, H.~Gil, G.~Kim, and A.~Kim, ``{HeLiPR}: Heterogeneous
  {LiDAR} dataset for inter-{LiDAR} place recognition under spatiotemporal
  variations,'' \emph{Int. J. Robot. Res.}, vol.~43, no.~12, pp. 1867--1883,
  2024.

\bibitem{knights2023wildplaces}
J.~Knights, K.~Vidanapathirana, M.~Ramezani, S.~Sridharan, C.~Fookes, and
  P.~Moghadam, ``{Wild-Places}: A large-scale dataset for lidar place
  recognition in unstructured natural environments,'' in \emph{Proc. IEEE Int.
  Conf. Robot. Autom. (ICRA)}, 2023.

\bibitem{uy2018pointnetvlad}
M.~A. Uy and G.~H. Lee, ``{PointNetVLAD}: Deep point cloud based retrieval for
  large-scale place recognition,'' in \emph{Proc. IEEE/CVF Conf. Comput. Vis.
  Pattern Recognit. (CVPR)}, 2018.

\bibitem{chen2020overlapnet}
X.~Chen \emph{et~al.}, ``{OverlapNet}: Loop closing for {LiDAR}-based {SLAM},''
  in \emph{Proc. Robot.: Sci. Syst. (RSS)}, 2020.

\bibitem{guo2019ishot}
J.~Guo, P.~V.~K. Borges, C.~Park, and A.~Gawel, ``Local descriptor for robust
  place recognition using {LiDAR} intensity,'' \emph{IEEE Robot. Autom. Lett.},
  vol.~4, no.~2, pp. 1470--1477, 2019.

\bibitem{frome2004regional}
A.~Frome, D.~Huber, R.~Kolluri, T.~B{\"u}low, and J.~Malik, ``Recognizing
  objects in range data using regional point descriptors,'' in \emph{Proc. Eur.
  Conf. Comput. Vis. (ECCV)}, 2004.

\bibitem{tombari2010usc}
F.~Tombari, S.~Salti, and L.~{Di Stefano}, ``Unique shape context for {3D} data
  description,'' in \emph{Proc. ACM Workshop 3D Object Retrieval (3DOR)}, 2010.

\bibitem{keetha2024anyloc}
N.~Keetha \emph{et~al.}, ``{AnyLoc}: Towards universal visual place
  recognition,'' \emph{IEEE Robot. Autom. Lett.}, vol.~9, no.~2, pp.
  1286--1293, 2024.

\bibitem{yue2026litept}
Y.~Yue \emph{et~al.}, ``{LitePT}: Lighter yet stronger point transformer,'' in
  \emph{Proc. IEEE/CVF Conf. Comput. Vis. Pattern Recognit. (CVPR)}, 2026.

\bibitem{tolias2016asmk}
G.~Tolias, Y.~Avrithis, and H.~J{\'e}gou, ``Image search with selective match
  kernels: Aggregation across single and multiple images,'' \emph{Int. J.
  Comput. Vis.}, vol. 116, no.~3, pp. 247--261, 2016.

\bibitem{vidanapathirana2023spectralgv}
K.~Vidanapathirana, P.~Moghadam, S.~Sridharan, and C.~Fookes, ``Spectral
  geometric verification: Re-ranking point cloud retrieval for metric
  localization,'' \emph{IEEE Robot. Autom. Lett.}, vol.~8, no.~5, pp.
  2494--2501, 2023.

\bibitem{leordeanu2005spectral}
M.~Leordeanu and M.~Hebert, ``A spectral technique for correspondence problems
  using pairwise constraints,'' in \emph{Proc. IEEE Int. Conf. Comput. Vis.
  (ICCV)}, 2005.

\bibitem{kabsch1976solution}
W.~Kabsch, ``A solution for the best rotation to relate two sets of vectors,''
  \emph{Acta Crystallogr. A}, vol.~32, no.~5, pp. 922--923, 1976.

\bibitem{besl1992icp}
P.~J. Besl and N.~D. McKay, ``A method for registration of {3-D} shapes,''
  \emph{IEEE Trans. Pattern Anal. Mach. Intell.}, vol.~14, no.~2, pp. 239--256,
  1992.

\bibitem{steder2011place}
B.~Steder, M.~Ruhnke, S.~Grzonka, and W.~Burgard, ``Place recognition in {3D}
  scans using a combination of bag of words and point feature based relative
  pose estimation,'' in \emph{Proc. IEEE/RSJ Int. Conf. Intell. Robots Syst.
  (IROS)}, 2011.

\bibitem{arandjelovic2016netvlad}
R.~Arandjelovi{\'c}, P.~Gronat, A.~Torii, T.~Pajdla, and J.~Sivic, ``{NetVLAD}:
  {CNN} architecture for weakly supervised place recognition,'' in \emph{Proc.
  IEEE Conf. Comput. Vis. Pattern Recognit. (CVPR)}, 2016.

\end{thebibliography}

\makeatletter
\newenvironment{widetable}{\par\begingroup\def\@captype{table}\centering\scriptsize}{\par\endgroup}
\@dblfptop 0pt \@dblfpsep 14pt \@dblfpbot 0pt plus 1fil
\makeatother
\newcommand{\rotationhead}{0$^\circ$ & 30$^\circ$ & 90$^\circ$}
\newcommand{\recallhead}{\hd{R@1} & \hd{R@5} & \hd{R@25}}
\newcommand{\sequencehead}{\hd{AUC} & \hd{$R_{100}$} & \hd{R@1} & \hd{30$^\circ$} & \hd{90$^\circ$}}
\newcommand{\flighthead}{& \multicolumn{3}{cG}{eee} & \multicolumn{3}{cG}{nya} & \multicolumn{3}{cG}{sbs} & \multicolumn{3}{cG}{rtp} & \multicolumn{3}{cG}{tnp} & \multicolumn{3}{c}{spms} \\
\cmidrule(r{\heatgap}){2-4}\cmidrule(r{\heatgap}){5-7}\cmidrule(r{\heatgap}){8-10}\cmidrule(r{\heatgap}){11-13}\cmidrule(r{\heatgap}){14-16}\cmidrule{17-19}
Method & \hd{01} & \hd{02} & \hd{03} & \hd{01} & \hd{02} & \hd{03} & \hd{01} & \hd{02} & \hd{03} & \hd{01} & \hd{02} & \hd{03} & \hd{01} & \hd{02} & \hd{03} & \hd{01} & \hd{02} & \hd{03} \\}

\twocolumn[{%
\begin{widetable}
\setlength{\tabcolsep}{6pt}
\caption{Maximum $F_1$ score on the scans as recorded.
In percent.
Best per column in bold.
Settings as in \cref{tab:upright}.}
\label{tab:f1}
\begin{tabular}{l ccccccccc}
\toprule
Method & \makecell{Newer\\College} & \makecell{Oxford\\forests} & HeLiPR & YUTO & \makecell{YUTO\\leveled} & KITTI 00 & NTU hh & NTU vv & NTU hv \\
\midrule
\method{} (ours) & \heat{92}91.9 & \heat{91}\textbf{90.6} & \heat{83}\textbf{82.9} & \heat{82}\textbf{82.4} & \heat{83}\textbf{82.7} & \heat{92}91.7 & \heat{88}\textbf{88.1} & \heat{66}\textbf{66.3} & \heat{29}29.4 \\
BEVPlace++~\cite{luo2025bevplacepp} & \heat{89}88.6 & \heat{49}48.9 & \heat{54}54.3 & \heat{72}71.6 & \heat{73}73.4 & \heat{91}90.6 & \heat{79}78.7 & \heat{65}65.3 & \heat{25}24.9 \\
BEVPlace++, our aug. & \heat{93}92.9 & \heat{54}54.3 & \heat{78}77.6 & \heat{73}73.0 & \heat{72}71.8 & \heat{90}90.1 & \heat{78}78.1 & \heat{64}64.1 & \heat{29}29.0 \\
BEVPlace++, our aug., re-rank & \heat{93}92.9 & \heat{59}58.8 & \heat{77}77.3 & \heat{70}70.2 & \heat{76}76.3 & \heat{90}89.8 & \heat{79}79.5 & \heat{64}63.8 & \heat{29}29.5 \\
BEVPlace++, our aug., re-rank, leveled & \heat{94}\textbf{93.8} & \heat{79}79.2 & \heat{76}76.4 & \heat{76}76.3 & \heat{76}76.3 & \heat{90}89.9 & \heat{79}79.2 & \heat{64}64.0 & \heat{32}\textbf{32.2} \\
HOTFLoc++~\cite{griffiths2026hotflocpp} & \heat{79}78.6 & \heat{56}56.1 & \heat{47}47.0 & \heat{40}39.9 & \heat{69}69.4 & \heat{83}83.5 & \heat{68}67.5 & \heat{57}56.6 & \heat{26}26.0 \\
HOTFLoc++, re-rank & \heat{73}73.4 & \heat{51}51.0 & \heat{68}67.9 & \heat{18}17.8 & \heat{61}61.4 & \heat{93}92.6 & \heat{72}71.5 & \heat{59}58.9 & \heat{25}25.3 \\
ImLPR~\cite{jung2025imlpr} & \heat{79}79.1 & \heat{40}39.9 & \heat{58}57.9 & \heat{73}73.4 & \heat{71}70.9 & \heat{86}85.5 & \heat{73}72.7 & \heat{65}64.5 & \heat{24}23.6 \\
LoGG3D-Net~\cite{vidanapathirana2022logg3d} & \heat{64}63.7 & \heat{40}40.2 & \heat{38}38.2 & \heat{16}15.8 & \heat{45}45.5 & \heat{85}85.3 & \heat{64}64.4 & \heat{55}55.1 & \heat{26}26.3 \\
MinkLoc3Dv2~\cite{komorowski2022minkloc3dv2} & \heat{65}65.4 & \heat{37}36.7 & \heat{42}42.1 & \heat{29}29.0 & \heat{42}42.2 & \heat{84}84.3 & \heat{63}62.8 & \heat{57}57.3 & \heat{25}25.0 \\
MinkLoc3Dv2, our aug. & \heat{48}47.7 & \heat{29}29.1 & \heat{19}19.1 & \heat{9}9.4 & \heat{11}11.0 & \heat{66}66.0 & \heat{59}58.5 & \heat{51}50.6 & \heat{27}27.5 \\
E2PN-GeM~\cite{lin2022se3equivariant} & \heat{65}64.8 & \heat{31}31.1 & \heat{23}23.0 & \heat{10}10.4 & \heat{12}12.3 & \heat{80}80.1 & \heat{63}62.6 & \heat{54}53.9 & \heat{27}27.3 \\
E2PN-NetVLAD~\cite{lin2022se3equivariant} & \heat{54}53.7 & \heat{27}27.5 & \heat{18}18.0 & \heat{3}3.3 & \heat{4}4.3 & \heat{77}76.6 & \heat{60}59.8 & \heat{52}51.7 & \heat{27}27.1 \\
BTC~\cite{yuan2024btc} & \heat{11}11.2 & \heat{64}64.3 & \heat{8}7.8 & \heat{9}9.3 & \heat{9}9.2 & \heat{94}\textbf{94.2} & \heat{1}0.9 & \heat{2}2.2 & \heat{0}0.0 \\
STD~\cite{yuan2023std} & \heat{10}9.8 & \heat{27}27.2 & \heat{5}5.1 & \heat{4}3.8 & \heat{4}4.5 & \heat{67}66.9 & \heat{4}3.6 & \heat{2}2.0 & \heat{1}0.6
\\
\bottomrule
\end{tabular}
\end{widetable}
}]

\appendix[Additional Results]
\label{sec:appendix}

This appendix complements the results of \cref{sec:experiments}, with the same protocol, data, and baselines.
Every number comes from the runs of \cref{tab:tilt,tab:upright}, except those of the control added in \cref{tab:leveling}.

\subsection{Maximum $F_1$ score}
The maximum $F_1$ score is the largest harmonic mean of precision and recall over the precision--recall sweep of \cref{sec:experiments}.
On the scans as recorded, \method{} has the highest score in six of the nine settings (\cref{tab:f1}).
The BEVPlace++ variants trained with our augmentation are ahead on Newer College, BTC and the re-ranked HOTFLoc++ on KITTI~00, and the two re-ranked BEVPlace++ variants on NTU~hv.

\subsection{Leveling from the scan alone}
The leveled BEVPlace++ of \cref{sec:experiments} receives the vertical from the ground truth or from the known mount.
Without such knowledge and without an inertial unit, the vertical can still be estimated from the scan, by fitting a ground plane.
As a further control, we level every scan in this way, in the database and in the queries.
Among the points within 40\,m of the sensor, random sample consensus (RANSAC) finds the plane with the most points within 0.15\,m of it, and a least-squares fit to these points refines it.
We orient its normal so that the sensor is above the plane, and apply the smallest rotation that makes this normal vertical.
BEVPlace++, with our augmentation and the re-ranking of \cref{sec:experiments}, is otherwise unchanged.

Leveled in this way, BEVPlace++ no longer collapses when the queries are rotated (\cref{tab:leveling}).
Compared with the leveling of \cref{tab:tilt}, it has a higher AUC on the Oxford forests and on YUTO, and is on par on KITTI~00.
It loses R@1 and $R_{100}$ on Newer College, and all three metrics on HeLiPR.
We attribute these losses to planes that are not the ground, such as walls, and that need not be the same at the two visits of a place.
\method{} has the highest $R_{100}$ in every column, the highest AUC except on KITTI~00, and the highest R@1 except on the Oxford forests and on YUTO at 90$^\circ$.

\newpage
\subsection{Further metrics}
\cref{tab:tilt} gives the R@1 under rotation, and \cref{tab:rotauc,tab:rotr100} add the AUC and the $R_{100}$ of the same runs.
With the queries rotated, \method{} has the highest $R_{100}$ on every dataset and the highest AUC on every dataset but KITTI~00.
\cref{tab:recall} reports the recall at 1, 5, and 25 on the scans as recorded, including the settings for which \cref{tab:tilt} has no R@1, the leveled YUTO scans and NTU VIRAL.
\method{} has the highest R@1 in six of the nine settings, the highest recall at 5 on HeLiPR only, and the highest recall at 25 on HeLiPR and on both YUTO settings.
Its recall at 25 is the ceiling of its shortlist (\cref{tab:abl}).

\subsection{Results per sequence}
The tables of \cref{sec:experiments} average each metric over the sequences of a dataset.
\cref{tab:seqnc,tab:seqoxford,tab:seqhelipr,tab:seqyuto} give the same metrics for each sequence, with its number of queries with a revisit, and \cref{tab:ntuauc,tab:ntur1} the AUC and the R@1 for each flight of NTU VIRAL.
KITTI~00 is a single sequence.
The R@1 of \method{} below that of the leveled BEVPlace++ on the Oxford forests comes from Wytham, the sequence with fewer revisits.

\begin{table*}[p]
\centering\scriptsize\setlength{\tabcolsep}{4pt}
\caption{Leveling from the scan alone.
BEVPlace++ on the scans as recorded, leveled as in \cref{tab:tilt}, and leveled with a plane fitted to each scan.
Queries as recorded (0$^\circ$) and rotated by 30$^\circ$ and 90$^\circ$.
AUC and $R_{100}$ in percent.
Best per column and metric in bold.}
\label{tab:leveling}
\begin{tabular}{l ccc G ccc G ccc G ccc G ccc}
\toprule
& \multicolumn{3}{cG}{Newer College} & \multicolumn{3}{cG}{Oxford forests} & \multicolumn{3}{cG}{HeLiPR} & \multicolumn{3}{cG}{YUTO} & \multicolumn{3}{c}{KITTI 00} \\
\cmidrule(r{\heatgap}){2-4}\cmidrule(r{\heatgap}){5-7}\cmidrule(r{\heatgap}){8-10}\cmidrule(r{\heatgap}){11-13}\cmidrule{14-16}
Method & \rotationhead & \rotationhead & \rotationhead & \rotationhead & \rotationhead \\
\midrule
\multicolumn{16}{l}{\emph{R@1}} \\
\method{} (ours) & \heat{94}\textbf{.935} & \heat{92}\textbf{.921} & \heat{93}\textbf{.934} & \heat{90}.900 & \heat{92}.920 & \heat{88}.876 & \heat{86}\textbf{.860} & \heat{87}\textbf{.869} & \heat{87}\textbf{.867} & \heat{83}\textbf{.834} & \heat{86}\textbf{.858} & \heat{84}.836 & \heat{96}\textbf{.957} & \heat{96}\textbf{.963} & \heat{96}\textbf{.958} \\
BEVPlace++, our aug., re-rank & \heat{92}.915 & \heat{86}.861 & \heat{34}.343 & \heat{90}.896 & \heat{62}.617 & \heat{7}.075 & \heat{84}.842 & \heat{79}.794 & \heat{5}.046 & \heat{75}.748 & \heat{66}.663 & \heat{14}.139 & \heat{91}.911 & \heat{90}.902 & \heat{7}.068 \\
\quad leveled as in \cref{tab:tilt} & \heat{93}.931 & \heat{92}.920 & \heat{92}.922 & \heat{94}.937 & \heat{94}\textbf{.937} & \heat{94}\textbf{.941} & \heat{84}.841 & \heat{84}.841 & \heat{84}.840 & \heat{79}.790 & \heat{82}.816 & \heat{78}.776 & \heat{91}.912 & \heat{91}.914 & \heat{91}.914 \\
\quad leveled from the scan & \heat{89}.888 & \heat{90}.896 & \heat{89}.895 & \heat{94}\textbf{.939} & \heat{92}.924 & \heat{94}\textbf{.941} & \heat{74}.741 & \heat{74}.742 & \heat{74}.741 & \heat{83}.831 & \heat{79}.790 & \heat{86}\textbf{.859} & \heat{92}.918 & \heat{91}.915 & \heat{92}.918
\\
\midrule
\multicolumn{16}{l}{\emph{AUC}} \\
\bottomrule
\end{tabular}
\end{table*}

\begin{table*}[p]
\centering\scriptsize\setlength{\tabcolsep}{4pt}
\caption{AUC under rotation.
In percent, for the runs of \cref{tab:tilt}.
Best per column in bold.}
\label{tab:rotauc}
\begin{tabular}{l ccc G ccc G ccc G ccc G ccc}
\toprule
& \multicolumn{3}{cG}{Newer College} & \multicolumn{3}{cG}{Oxford forests} & \multicolumn{3}{cG}{HeLiPR} & \multicolumn{3}{cG}{YUTO} & \multicolumn{3}{c}{KITTI 00} \\
\cmidrule(r{\heatgap}){2-4}\cmidrule(r{\heatgap}){5-7}\cmidrule(r{\heatgap}){8-10}\cmidrule(r{\heatgap}){11-13}\cmidrule{14-16}
Method & \rotationhead & \rotationhead & \rotationhead & \rotationhead & \rotationhead \\
\midrule
\method{} (ours) & \heat{96}\textbf{96.3} & \heat{96}\textbf{96.1} & \heat{96}\textbf{95.8} & \heat{93}\textbf{93.4} & \heat{93}\textbf{92.8} & \heat{92}\textbf{91.6} & \heat{83}\textbf{83.1} & \heat{85}\textbf{84.7} & \heat{84}\textbf{84.4} & \heat{84}\textbf{84.2} & \heat{85}\textbf{85.5} & \heat{85}\textbf{85.0} & \heat{92}92.5 & \heat{92}92.4 & \heat{92}92.5 \\
BEVPlace++~\cite{luo2025bevplacepp} & \heat{88}87.5 & \heat{49}49.4 & \heat{20}20.0 & \heat{47}47.5 & \heat{16}16.4 & \heat{0}0.2 & \heat{53}53.5 & \heat{33}33.2 & \heat{0}0.1 & \heat{71}70.9 & \heat{20}20.3 & \heat{1}1.3 & \heat{94}93.5 & \heat{91}90.5 & \heat{0}0.1 \\
BEVPlace++, our aug. & \heat{90}90.2 & \heat{71}70.8 & \heat{24}23.6 & \heat{56}55.9 & \heat{39}38.7 & \heat{2}1.6 & \heat{79}79.2 & \heat{72}71.8 & \heat{2}1.8 & \heat{70}69.7 & \heat{41}40.6 & \heat{3}2.6 & \heat{94}93.5 & \heat{94}\textbf{93.7} & \heat{2}1.6 \\
BEVPlace++, our aug., re-rank & \heat{92}91.6 & \heat{74}74.4 & \heat{24}23.7 & \heat{61}61.0 & \heat{44}43.6 & \heat{2}1.5 & \heat{78}78.2 & \heat{71}70.5 & \heat{2}2.0 & \heat{69}69.4 & \heat{36}35.7 & \heat{2}2.4 & \heat{93}93.1 & \heat{93}92.8 & \heat{2}2.0 \\
BEVPlace++, our aug., re-rank, leveled & \heat{92}91.6 & \heat{90}90.1 & \heat{91}91.1 & \heat{84}83.7 & \heat{85}84.8 & \heat{84}84.3 & \heat{77}77.3 & \heat{78}77.6 & \heat{78}77.8 & \heat{73}73.0 & \heat{70}70.0 & \heat{69}69.1 & \heat{93}93.2 & \heat{93}93.1 & \heat{93}\textbf{93.2} \\
\bottomrule
\end{tabular}
\end{table*}

\begin{table*}[p]
\centering\scriptsize\setlength{\tabcolsep}{4pt}
\caption{$R_{100}$ under rotation.
In percent, for the runs of \cref{tab:tilt}.
Best per column in bold.}
\label{tab:rotr100}
\begin{tabular}{l ccc G ccc G ccc G ccc G ccc}
\toprule
& \multicolumn{3}{cG}{Newer College} & \multicolumn{3}{cG}{Oxford forests} & \multicolumn{3}{cG}{HeLiPR} & \multicolumn{3}{cG}{YUTO} & \multicolumn{3}{c}{KITTI 00} \\
\cmidrule(r{\heatgap}){2-4}\cmidrule(r{\heatgap}){5-7}\cmidrule(r{\heatgap}){8-10}\cmidrule(r{\heatgap}){11-13}\cmidrule{14-16}
Method & \rotationhead & \rotationhead & \rotationhead & \rotationhead & \rotationhead \\
\midrule
\method{} (ours) & \heat{73}\textbf{73.2} & \heat{73}\textbf{72.7} & \heat{73}\textbf{73.3} & \heat{77}\textbf{77.2} & \heat{80}\textbf{79.6} & \heat{77}\textbf{76.7} & \heat{45}\textbf{44.6} & \heat{47}\textbf{47.3} & \heat{46}\textbf{45.9} & \heat{66}\textbf{65.9} & \heat{68}\textbf{67.9} & \heat{70}\textbf{69.6} & \heat{84}84.2 & \heat{85}\textbf{84.8} & \heat{85}\textbf{84.8} \\
BEVPlace++~\cite{luo2025bevplacepp} & \heat{24}24.0 & \heat{2}2.1 & \heat{1}0.8 & \heat{12}11.7 & \heat{1}1.1 & \heat{0}0.0 & \heat{23}23.5 & \heat{1}1.5 & \heat{0}0.0 & \heat{22}22.5 & \heat{1}0.6 & \heat{0}0.0 & \heat{83}82.7 & \heat{60}59.7 & \heat{0}0.0 \\
BEVPlace++, our aug. & \heat{46}46.2 & \heat{19}18.7 & \heat{0}0.3 & \heat{18}17.9 & \heat{2}2.2 & \heat{0}0.0 & \heat{28}27.8 & \heat{19}19.4 & \heat{0}0.0 & \heat{35}34.8 & \heat{8}8.2 & \heat{0}0.3 & \heat{82}82.0 & \heat{80}79.7 & \heat{0}0.0 \\
BEVPlace++, our aug., re-rank & \heat{57}57.3 & \heat{17}16.8 & \heat{0}0.3 & \heat{19}19.1 & \heat{4}3.6 & \heat{0}0.0 & \heat{26}25.9 & \heat{19}19.4 & \heat{0}0.0 & \heat{38}37.6 & \heat{7}6.9 & \heat{0}0.1 & \heat{81}81.4 & \heat{80}80.1 & \heat{0}0.0 \\
BEVPlace++, our aug., re-rank, leveled & \heat{61}61.1 & \heat{60}59.5 & \heat{58}57.8 & \heat{41}41.0 & \heat{40}39.6 & \heat{36}35.8 & \heat{28}27.5 & \heat{27}27.0 & \heat{28}28.2 & \heat{31}31.3 & \heat{42}42.1 & \heat{28}28.0 & \heat{81}80.9 & \heat{82}81.8 & \heat{81}81.4 \\
\bottomrule
\end{tabular}
\end{table*}

\begin{table*}[p]
\centering\scriptsize\setlength{\tabcolsep}{4pt}
\caption{Recall at 1, 5, and 25 on the scans as recorded.
Best per column in bold.
Settings as in \cref{tab:upright}.}
\label{tab:recall}
\begin{tabular}{l ccc G ccc G ccc G ccc G ccc G ccc}
\toprule
& \multicolumn{3}{cG}{Newer College} & \multicolumn{3}{cG}{Oxford forests} & \multicolumn{3}{cG}{HeLiPR} & \multicolumn{3}{cG}{YUTO} & \multicolumn{3}{cG}{YUTO leveled} & \multicolumn{3}{c}{KITTI 00} \\
\cmidrule(r{\heatgap}){2-4}\cmidrule(r{\heatgap}){5-7}\cmidrule(r{\heatgap}){8-10}\cmidrule(r{\heatgap}){11-13}\cmidrule(r{\heatgap}){14-16}\cmidrule{17-19}
Method & \recallhead & \recallhead & \recallhead & \recallhead & \recallhead & \recallhead \\
\midrule
\method{} (ours) & \heat{94}\textbf{.935} & \heat{96}.956 & \heat{98}.984 & \heat{90}.900 & \heat{95}.952 & \heat{98}.975 & \heat{86}\textbf{.860} & \heat{88}\textbf{.884} & \heat{89}\textbf{.888} & \heat{83}\textbf{.834} & \heat{91}.911 & \heat{97}\textbf{.967} & \heat{83}.834 & \heat{89}.890 & \heat{96}\textbf{.964} & \heat{96}\textbf{.957} & \heat{97}.966 & \heat{97}.974 \\
BEVPlace++~\cite{luo2025bevplacepp} & \heat{88}.884 & \heat{96}.957 & \heat{99}\textbf{.991} & \heat{59}.591 & \heat{80}.797 & \heat{92}.922 & \heat{64}.639 & \heat{74}.739 & \heat{80}.804 & \heat{74}.738 & \heat{87}.873 & \heat{90}.903 & \heat{84}\textbf{.840} & \heat{93}.927 & \heat{93}.935 & \heat{93}.933 & \heat{96}.956 & \heat{98}.980 \\
BEVPlace++, our aug. & \heat{91}.912 & \heat{96}.959 & \heat{98}.980 & \heat{73}.727 & \heat{88}.875 & \heat{96}.957 & \heat{81}.813 & \heat{86}.864 & \heat{87}.872 & \heat{83}.832 & \heat{90}.904 & \heat{94}.942 & \heat{82}.820 & \heat{91}.910 & \heat{95}.949 & \heat{91}.911 & \heat{92}.919 & \heat{94}.942 \\
BEVPlace++, our aug., re-rank & \heat{92}.915 & \heat{96}.964 & \heat{98}.980 & \heat{90}.896 & \heat{95}.946 & \heat{96}.957 & \heat{84}.842 & \heat{87}.870 & \heat{87}.872 & \heat{75}.748 & \heat{91}.911 & \heat{94}.942 & \heat{79}.790 & \heat{94}\textbf{.940} & \heat{95}.949 & \heat{91}.911 & \heat{93}.926 & \heat{94}.942 \\
\bottomrule
\end{tabular}

\vspace{6pt}
\begin{tabular}{l ccc G ccc G ccc}
\toprule
& \multicolumn{3}{cG}{NTU hh} & \multicolumn{3}{cG}{NTU vv} & \multicolumn{3}{c}{NTU hv} \\
\cmidrule(r{\heatgap}){2-4}\cmidrule(r{\heatgap}){5-7}\cmidrule{8-10}
Method & \recallhead & \recallhead & \recallhead \\
\midrule
\method{} (ours) & \heat{87}\textbf{.875} & \heat{91}.914 & \heat{93}.935 & \heat{64}\textbf{.644} & \heat{74}.743 & \heat{83}.833 & \heat{24}.241 & \heat{38}.385 & \heat{54}.535 \\
BEVPlace++~\cite{luo2025bevplacepp} & \heat{77}.772 & \heat{86}.865 & \heat{93}.927 & \heat{59}.588 & \heat{69}.693 & \heat{79}.794 & \heat{19}.185 & \heat{29}.292 & \heat{45}.452 \\
BEVPlace++, our aug. & \heat{80}.805 & \heat{88}.883 & \heat{94}\textbf{.941} & \heat{60}.605 & \heat{71}.713 & \heat{82}.820 & \heat{22}.218 & \heat{36}.357 & \heat{54}.538 \\
BEVPlace++, our aug., re-rank & \heat{86}.859 & \heat{92}\textbf{.919} & \heat{94}\textbf{.941} & \heat{62}.619 & \heat{73}.731 & \heat{82}.820 & \heat{22}.223 & \heat{38}.380 & \heat{54}.538 \\
BEVPlace++, our aug., re-rank, leveled & \heat{85}.848 & \heat{92}.916 & \heat{94}.940 & \heat{63}.631 & \heat{75}\textbf{.748} & \heat{82}.820 & \heat{25}\textbf{.246} & \heat{41}\textbf{.410} & \heat{56}.559 \\
HOTFLoc++~\cite{griffiths2026hotflocpp} & \heat{66}.657 & \heat{81}.808 & \heat{90}.898 & \heat{55}.546 & \heat{69}.686 & \heat{81}.813 & \heat{20}.197 & \heat{34}.342 & \heat{55}.546 \\
\bottomrule
\end{tabular}
\end{table*}

\begin{table*}[p]
\centering\scriptsize\setlength{\tabcolsep}{3pt}
\caption{Newer College per sequence.
AUC, $R_{100}$, and R@1 on the scans as recorded, then R@1 with the queries rotated by 30$^\circ$ and 90$^\circ$.
AUC and $R_{100}$ in percent.
In parentheses, the queries with a revisit.
Best per column in bold.}
\label{tab:seqnc}
\begin{tabular}{l ccccc G ccccc G ccccc G ccccc}
\toprule
& \multicolumn{5}{cG}{Cloister (489)} & \multicolumn{5}{cG}{Maths-Easy (40)} & \multicolumn{5}{cG}{Stairs (176)} & \multicolumn{5}{c}{Underground-Easy (132)}
\\
\cmidrule(r{\heatgap}){2-6}\cmidrule(r{\heatgap}){7-11}\cmidrule(r{\heatgap}){12-16}\cmidrule{17-21}
Method & \sequencehead & \sequencehead & \sequencehead & \sequencehead \\
\midrule
\method{} (ours) & \heat{94}94.3 & \heat{57}\textbf{56.9} & \heat{97}.967 & \heat{97}.967 & \heat{97}.965 & \heat{100}\textbf{100.0} & \heat{98}97.5 & \heat{98}.975 & \heat{98}\textbf{.975} & \heat{100}\textbf{1.00} & \heat{98}\textbf{98.0} & \heat{60}\textbf{60.2} & \heat{88}\textbf{.875} & \heat{82}\textbf{.818} & \heat{85}\textbf{.847} & \heat{93}92.8 & \heat{78}78.0 & \heat{92}.924 & \heat{92}.924 & \heat{92}.924 \\
BEVPlace++~\cite{luo2025bevplacepp} & \heat{94}94.0 & \heat{3}3.3 & \heat{96}.959 & \heat{79}.789 & \heat{11}.108 & \heat{95}94.7 & \heat{45}45.0 & \heat{80}.800 & \heat{32}.325 & \heat{0}.000 & \heat{71}71.2 & \heat{1}0.6 & \heat{83}.830 & \heat{70}.705 & \heat{59}.591 & \heat{90}90.3 & \heat{47}47.0 & \heat{95}.947 & \heat{81}.811 & \heat{33}.326 \\
BEVPlace++, our aug. & \heat{97}97.2 & \heat{15}14.5 & \heat{97}.973 & \heat{93}.926 & \heat{18}.184 & \heat{99}99.5 & \heat{82}82.5 & \heat{95}.950 & \heat{52}.525 & \heat{22}.225 & \heat{66}66.1 & \heat{0}0.0 & \heat{74}.739 & \heat{74}.739 & \heat{65}.653 & \heat{98}\textbf{98.1} & \heat{88}\textbf{87.9} & \heat{98}\textbf{.985} & \heat{94}.939 & \heat{23}.227 \\
BEVPlace++, our aug., re-rank & \heat{98}97.7 & \heat{48}48.5 & \heat{97}.969 & \heat{92}.924 & \heat{20}.196 & \heat{100}99.9 & \heat{95}95.0 & \heat{95}.950 & \heat{80}.800 & \heat{28}.275 & \heat{71}71.1 & \heat{0}0.0 & \heat{77}.773 & \heat{78}.778 & \heat{66}.659 & \heat{98}97.6 & \heat{86}85.6 & \heat{97}.970 & \heat{94}.939 & \heat{24}.242 \\
\bottomrule
\end{tabular}
\end{table*}

\begin{table*}[p]
\centering\scriptsize\setlength{\tabcolsep}{4pt}
\caption{Oxford forests per sequence.
Columns as in \cref{tab:seqnc}.}
\label{tab:seqoxford}
\begin{tabular}{l ccccc G ccccc}
\toprule
& \multicolumn{5}{cG}{Evo (546)} & \multicolumn{5}{c}{Wytham (54)}
\\
\cmidrule(r{\heatgap}){2-6}\cmidrule{7-11}
Method & \sequencehead & \sequencehead \\
\midrule
\method{} (ours) & \heat{99}\textbf{99.1} & \heat{79}\textbf{78.6} & \heat{95}\textbf{.949} & \heat{93}\textbf{.932} & \heat{94}\textbf{.938} & \heat{88}\textbf{87.8} & \heat{76}\textbf{75.9} & \heat{85}.852 & \heat{91}.907 & \heat{81}.815 \\
BEVPlace++~\cite{luo2025bevplacepp} & \heat{82}82.1 & \heat{23}23.4 & \heat{74}.737 & \heat{30}.303 & \heat{1}.007 & \heat{13}12.9 & \heat{0}0.0 & \heat{44}.444 & \heat{17}.167 & \heat{0}.000 \\
BEVPlace++, our aug. & \heat{91}91.3 & \heat{32}32.1 & \heat{84}.844 & \heat{71}.710 & \heat{5}.046 & \heat{20}20.5 & \heat{4}3.7 & \heat{61}.611 & \heat{28}.278 & \heat{11}.111 \\
BEVPlace++, our aug., re-rank & \heat{92}92.3 & \heat{34}34.4 & \heat{90}.903 & \heat{79}.790 & \heat{4}.039 & \heat{30}29.7 & \heat{4}3.7 & \heat{89}.889 & \heat{44}.444 & \heat{11}.111 \\
BEVPlace++, our aug., re-rank, leveled & \heat{92}92.0 & \heat{32}32.1 & \heat{91}.912 & \heat{91}.912 & \heat{92}.919 & \heat{75}75.5 & \heat{50}50.0 & \heat{96}\textbf{.963} & \heat{96}\textbf{.963} & \heat{96}\textbf{.963} \\
HOTFLoc++~\cite{griffiths2026hotflocpp} & \heat{76}76.0 & \heat{12}11.7 & \heat{61}.609 & \heat{14}.138 & \heat{4}.042 & \heat{42}41.9 & \heat{17}16.7 & \heat{67}.667 & \heat{37}.370 & \heat{7}.074 \\
\bottomrule
\end{tabular}
\end{table*}

\begin{table*}[p]
\centering\scriptsize\setlength{\tabcolsep}{4pt}
\caption{HeLiPR per sequence.
Columns as in \cref{tab:seqnc}.}
\label{tab:seqhelipr}
\begin{tabular}{l ccccc G ccccc G ccccc}
\toprule
& \multicolumn{5}{cG}{Town01, VLP-16 (1\,769)} & \multicolumn{5}{cG}{Town01, OS2-128 (1\,779)} & \multicolumn{5}{c}{Town03, VLP-16 (2\,273)}
\\
\cmidrule(r{\heatgap}){2-6}\cmidrule(r{\heatgap}){7-11}\cmidrule{12-16}
Method & \sequencehead & \sequencehead & \sequencehead \\
\midrule
\method{} (ours) & \heat{78}\textbf{77.5} & \heat{13}13.3 & \heat{82}\textbf{.821} & \heat{82}\textbf{.823} & \heat{82}\textbf{.820} & \heat{90}\textbf{90.4} & \heat{71}\textbf{71.4} & \heat{93}\textbf{.926} & \heat{92}\textbf{.918} & \heat{92}\textbf{.924} & \heat{81}\textbf{81.3} & \heat{49}49.1 & \heat{83}\textbf{.833} & \heat{87}\textbf{.867} & \heat{86}\textbf{.858} \\
BEVPlace++~\cite{luo2025bevplacepp} & \heat{19}19.3 & \heat{3}2.9 & \heat{41}.405 & \heat{25}.248 & \heat{0}.002 & \heat{73}72.8 & \heat{18}17.8 & \heat{83}.826 & \heat{62}.619 & \heat{1}.008 & \heat{68}68.4 & \heat{50}49.8 & \heat{69}.686 & \heat{56}.563 & \heat{0}.003 \\
BEVPlace++, our aug. & \heat{70}70.1 & \heat{9}8.5 & \heat{75}.754 & \heat{70}.695 & \heat{4}.041 & \heat{88}88.2 & \heat{25}24.9 & \heat{91}.906 & \heat{88}.883 & \heat{2}.021 & \heat{79}79.4 & \heat{50}49.9 & \heat{78}.780 & \heat{75}.750 & \heat{6}.062 \\
BEVPlace++, our aug., re-rank & \heat{70}70.0 & \heat{7}6.8 & \heat{79}.789 & \heat{72}.722 & \heat{4}.036 & \heat{85}85.4 & \heat{22}22.0 & \heat{92}.922 & \heat{88}.876 & \heat{2}.022 & \heat{79}79.2 & \heat{49}48.9 & \heat{82}.817 & \heat{78}.783 & \heat{8}.081 \\
BEVPlace++, our aug., re-rank, leveled & \heat{69}69.0 & \heat{8}7.6 & \heat{79}.789 & \heat{79}.789 & \heat{79}.787 & \heat{84}83.8 & \heat{28}28.4 & \heat{91}.913 & \heat{91}.911 & \heat{92}.916 & \heat{79}79.2 & \heat{47}46.5 & \heat{82}.820 & \heat{82}.822 & \heat{82}.817 \\
\bottomrule
\end{tabular}
\end{table*}

\begin{table*}[p]
\centering\scriptsize\setlength{\tabcolsep}{4pt}
\caption{YUTO per sequence.
Columns as in \cref{tab:seqnc}.
Leveled: the scans leveled with the known mount, as recorded only.}
\label{tab:seqyuto}
\begin{tabular}{l ccccc G ccccc G ccc G ccc}
\toprule
& \multicolumn{5}{cG}{B (22)} & \multicolumn{5}{cG}{C (625)} & \multicolumn{3}{cG}{B, leveled (22)} & \multicolumn{3}{c}{C, leveled (625)}
\\
\cmidrule(r{\heatgap}){2-6}\cmidrule(r{\heatgap}){7-11}\cmidrule(r{\heatgap}){12-14}\cmidrule{15-17}
Method & \sequencehead & \sequencehead & \hd{AUC} & \hd{$R_{100}$} & \hd{R@1} & \hd{AUC} & \hd{$R_{100}$} & \hd{R@1} \\
\midrule
\method{} (ours) & \heat{81}\textbf{80.8} & \heat{68}\textbf{68.2} & \heat{77}.773 & \heat{82}\textbf{.818} & \heat{77}\textbf{.773} & \heat{88}\textbf{87.7} & \heat{64}\textbf{63.5} & \heat{90}.896 & \heat{90}.898 & \heat{90}.899 & \heat{81}\textbf{81.3} & \heat{68}\textbf{68.2} & \heat{77}.773 & \heat{89}\textbf{88.6} & \heat{65}\textbf{65.4} & \heat{90}.896 \\
BEVPlace++~\cite{luo2025bevplacepp} & \heat{61}61.4 & \heat{18}18.2 & \heat{64}.636 & \heat{59}.591 & \heat{14}.136 & \heat{80}80.3 & \heat{27}26.7 & \heat{84}.840 & \heat{45}.450 & \heat{7}.069 & \heat{70}70.1 & \heat{50}50.0 & \heat{82}\textbf{.818} & \heat{82}82.3 & \heat{49}48.6 & \heat{86}.861 \\
BEVPlace++, our aug. & \heat{57}57.2 & \heat{18}18.2 & \heat{82}\textbf{.818} & \heat{77}.773 & \heat{5}.045 & \heat{82}82.1 & \heat{51}51.4 & \heat{85}.846 & \heat{66}.659 & \heat{15}.150 & \heat{60}60.1 & \heat{23}22.7 & \heat{77}.773 & \heat{86}85.5 & \heat{47}46.6 & \heat{87}.867 \\
BEVPlace++, our aug., re-rank & \heat{56}56.3 & \heat{27}27.3 & \heat{64}.636 & \heat{64}.636 & \heat{14}.136 & \heat{83}82.5 & \heat{48}48.0 & \heat{86}.859 & \heat{69}.690 & \heat{14}.141 & \heat{60}60.2 & \heat{18}18.2 & \heat{68}.682 & \heat{86}85.9 & \heat{44}44.3 & \heat{90}\textbf{.899} \\
BEVPlace++, our aug., re-rank, leveled & \heat{60}60.2 & \heat{18}18.2 & \heat{68}.682 & \heat{73}.727 & \heat{64}.636 & \heat{86}85.9 & \heat{44}44.3 & \heat{90}\textbf{.899} & \heat{91}\textbf{.906} & \heat{92}\textbf{.915} & \heat{60}60.2 & \heat{18}18.2 & \heat{68}.682 & \heat{86}85.9 & \heat{44}44.3 & \heat{90}\textbf{.899} \\
\bottomrule
\end{tabular}
\end{table*}

\begin{table*}[p]
\centering\scriptsize\setlength{\tabcolsep}{3.8pt}
\caption{NTU VIRAL per flight, AUC.
In percent, on the scans as recorded.
Best per column and setting in bold.}
\label{tab:ntuauc}
\begin{tabular}{l ccc G ccc G ccc G ccc G ccc G ccc}
\toprule
\flighthead
queries with a revisit & 758 & 431 & 251 & 761 & 1\,083 & 1\,074 & 707 & 789 & 719 & 658 & 409 & 488 & 1\,264 & 672 & 461 & 303 & 196 & 66
\\
\midrule
\multicolumn{19}{l}{\emph{hh, both sensors horizontal}} \\
\method{} (ours) & \heat{99}\textbf{99.4} & \heat{99}\textbf{99.3} & \heat{97}\textbf{97.2} & \heat{99}\textbf{98.9} & \heat{97}96.9 & \heat{99}\textbf{99.3} & \heat{95}\textbf{94.8} & \heat{96}\textbf{96.1} & \heat{99}\textbf{98.9} & \heat{93}\textbf{92.6} & \heat{99}\textbf{99.1} & \heat{96}\textbf{96.2} & \heat{98}\textbf{97.6} & \heat{85}\textbf{85.4} & \heat{73}\textbf{73.1} & \heat{80}\textbf{80.0} & \heat{64}\textbf{63.9} & \heat{96}\textbf{96.3} \\
BEVPlace++~\cite{luo2025bevplacepp} & \heat{95}95.0 & \heat{98}97.8 & \heat{81}81.3 & \heat{92}91.6 & \heat{98}97.6 & \heat{96}96.5 & \heat{80}79.6 & \heat{80}80.0 & \heat{88}88.0 & \heat{85}85.0 & \heat{97}96.7 & \heat{84}83.8 & \heat{95}94.7 & \heat{82}81.6 & \heat{62}62.3 & \heat{64}63.6 & \heat{16}16.3 & \heat{75}75.4 \\
BEVPlace++, our aug. & \heat{93}93.5 & \heat{98}97.9 & \heat{89}88.7 & \heat{96}95.5 & \heat{99}98.5 & \heat{99}98.6 & \heat{87}86.9 & \heat{82}82.4 & \heat{91}91.1 & \heat{80}80.4 & \heat{96}96.4 & \heat{71}70.7 & \heat{95}95.0 & \heat{78}77.5 & \heat{72}71.6 & \heat{65}65.5 & \heat{15}15.3 & \heat{43}42.6 \\
BEVPlace++, our aug., re-rank & \heat{97}96.6 & \heat{98}97.9 & \heat{91}90.9 & \heat{94}94.2 & \heat{98}98.4 & \heat{98}98.0 & \heat{92}91.9 & \heat{84}84.5 & \heat{93}92.9 & \heat{83}82.8 & \heat{97}96.8 & \heat{79}78.9 & \heat{96}95.6 & \heat{77}76.9 & \heat{70}70.3 & \heat{52}52.0 & \heat{22}21.8 & \heat{44}44.1 \\
\bottomrule
\end{tabular}
\end{table*}

\begin{table*}[p]
\centering\scriptsize\setlength{\tabcolsep}{3.8pt}
\caption{NTU VIRAL per flight, R@1.
On the scans as recorded.
Best per column and setting in bold.}
\label{tab:ntur1}
\begin{tabular}{l ccc G ccc G ccc G ccc G ccc G ccc}
\toprule
\flighthead
queries with a revisit & 758 & 431 & 251 & 761 & 1\,083 & 1\,074 & 707 & 789 & 719 & 658 & 409 & 488 & 1\,264 & 672 & 461 & 303 & 196 & 66
\\
\midrule
\multicolumn{19}{l}{\emph{hh, both sensors horizontal}} \\
\method{} (ours) & \heat{93}.927 & \heat{94}.940 & \heat{93}.932 & \heat{89}.894 & \heat{93}.928 & \heat{95}\textbf{.945} & \heat{87}.867 & \heat{83}\textbf{.833} & \heat{95}\textbf{.946} & \heat{85}\textbf{.850} & \heat{94}.944 & \heat{94}\textbf{.936} & \heat{93}\textbf{.926} & \heat{76}\textbf{.760} & \heat{67}\textbf{.670} & \heat{89}\textbf{.894} & \heat{57}\textbf{.571} & \heat{98}.985 \\
BEVPlace++~\cite{luo2025bevplacepp} & \heat{83}.833 & \heat{93}.926 & \heat{80}.797 & \heat{87}.870 & \heat{90}.896 & \heat{87}.868 & \heat{74}.736 & \heat{76}.757 & \heat{76}.759 & \heat{78}.775 & \heat{89}.895 & \heat{83}.832 & \heat{85}.852 & \heat{75}.746 & \heat{54}.540 & \heat{64}.644 & \heat{21}.214 & \heat{95}.955 \\
BEVPlace++, our aug. & \heat{83}.831 & \heat{93}.926 & \heat{83}.829 & \heat{89}.887 & \heat{95}\textbf{.955} & \heat{95}\textbf{.945} & \heat{82}.820 & \heat{77}.771 & \heat{84}.844 & \heat{74}.739 & \heat{92}.919 & \heat{77}.768 & \heat{88}.880 & \heat{73}.728 & \heat{66}.655 & \heat{71}.706 & \heat{28}.281 & \heat{100}\textbf{1.00} \\
BEVPlace++, our aug., re-rank & \heat{94}\textbf{.939} & \heat{95}\textbf{.949} & \heat{94}.940 & \heat{89}.892 & \heat{95}.953 & \heat{93}.930 & \heat{90}\textbf{.904} & \heat{83}.825 & \heat{92}.923 & \heat{84}.840 & \heat{95}\textbf{.951} & \heat{91}.906 & \heat{90}.903 & \heat{74}.735 & \heat{66}.659 & \heat{74}.736 & \heat{50}.500 & \heat{97}.970 \\
\bottomrule
\end{tabular}
\end{table*}
 
\end{document}